\documentclass[sigconf,10pt,screen,nonacm]{acmart}

\setcopyright{none}
\copyrightyear{2026}
\acmYear{2026}
\acmDOI{XXXXXXX.XXXXXXX}
\acmConference[MobiSys '27]{The 25th Annual International Conference on Mobile Systems, Applications and Services}{June 21--25, 2027}{Ho Chi Minh City, Vietnam}
\acmISBN{978-1-4503-XXXX-X/2026/XX}

\renewcommand\footnotetextcopyrightpermission[1]{}
\usepackage{subcaption}
\makeatletter
\if@ACM@anonymous
  
\else
  
\fi
\makeatother
\usepackage{tikz}
\usepackage{stfloats} %
\usetikzlibrary{arrows.meta,positioning,fit,calc,backgrounds,decorations.pathreplacing}
\newcommand{\TODO}[1][]{\textcolor{red}{\textbf{TODO}\ifx\relax#1\relax\else: #1\fi}}
\makeatletter
\newcommand{\nvdef}[2]{\expandafter\def\csname nv@#1\endcsname{#2}}
\newcommand{\nv}[1]{\@ifundefined{nv@#1}{\textcolor{red}{\textbf{??}}\PackageWarning{nv}{Undefined number `#1'}}{\csname nv@#1\endcsname}}
\makeatother
\nvdef{n/datasets}{16}
\nvdef{mean/lw/f1}{79.0}
\nvdef{mean/mh/f1}{79.5}
\nvdef{mean/full/sd}{1.5}
\nvdef{gm/lw/latency}{3.36}
\nvdef{gm/cnn/latency/n}{8}
\nvdef{gmfull/lw/latency}{2.65}
\nvdef{gmfull/lw/ram}{3.26}
\nvdef{gmfull/lw/flash}{1.46}
\nvdef{gmfull/lw/params}{1.33}
\nvdef{gmfull/lw/macs}{0.98}
\nvdef{gmfull/tinier/latency}{6.26}
\nvdef{gmfull/tinier/ram}{12}
\nvdef{gmfull/cnn/latency}{86}
\nvdef{gmfull/tiny/latency}{27}
\nvdef{gmfull/rf/latency}{0.03}
\nvdef{gmfull/rf/ram}{0.54}
\nvdef{gmfull/rf/flash}{1.19}
\nvdef{gmfull/mh/macs}{0.46}
\nvdef{gmfull/lw/latency/direct}{2.45}
\nvdef{fold/lw/latency}{0.84}
\nvdef{fold/lw/flash}{1.13}
\nvdef{ptq/lw/drop}{3.8}
\nvdef{ptq/lwfull/drop}{15.2}
\nvdef{ptq/tinier/drop}{4.3}
\nvdef{ptq/cnn/drop}{1.5}
\nvdef{ptq/tiny/fail/n}{10}
\nvdef{ptq/mlp/int8}{4.1}
\nvdef{ptq/rf/drop}{0.5}
\nvdef{ptq/full/drop}{1.5}
\nvdef{ptq/full/int8}{79.1}
\nvdef{ptq/mh/drop}{2.6}
\nvdef{ptq/calibration}{256}
\nvdef{ptq/check}{200}
\nvdef{ptq/tinier/fail}{UTD-MHAD}
\nvdef{ptq/full/minus/lw}{3.8}
\nvdef{ptq/full/better/lw/n}{14}
\nvdef{mean/rf/f1}{76.4}
\nvdef{mean/full/f1}{80.6}
\nvdef{vsfull/lw/delta}{$+1.5$}
\nvdef{vsfull/lw/better}{13}
\nvdef{vsfull/lwfull/delta}{$+4.4$}
\nvdef{vsfull/lwfull/better}{14}
\nvdef{vsfull/tinier/delta}{$+0.3$}
\nvdef{vsfull/tinier/better}{11}
\nvdef{vsfull/cnn/delta}{$+0.6$}
\nvdef{vsfull/cnn/better}{12}
\nvdef{vsfull/tiny/delta}{$+0.9$}
\nvdef{vsfull/tiny/better}{12}
\nvdef{vsfull/mlp/delta}{$+4.4$}
\nvdef{vsfull/mlp/better}{15}
\nvdef{vsfull/rf/delta}{$+4.2$}
\nvdef{vsfull/rf/better}{11}
\nvdef{mean/best/model}{TinierHAR}
\nvdef{mean/best/f1}{80.3}
\nvdef{mean/f1/range}{4.4}
\nvdef{ptq/fit/lw/delta}{$+3.8$}
\nvdef{ptq/fit/lw/float}{$+1.5$}
\nvdef{ptq/fit/tinier/delta}{$+3.2$}
\nvdef{ptq/fit/tinier/float}{$+1.3$}
\nvdef{vsfull/cnn/fit/delta}{$-1.0$}
\nvdef{ptq/fit/cnn/delta}{$-2.2$}
\nvdef{ptq/fit/cnn/float}{$-1.0$}
\nvdef{ptq/fit/rf/delta}{$+3.1$}
\nvdef{ptq/fit/rf/float}{$+4.2$}
\nvdef{sig/mlp/p}{$<$0.001}
\nvdef{sig/lwfull/p}{0.016}
\nvdef{sig/lw/p}{0.026}
\nvdef{sig/rf/p}{0.086}
\nvdef{sig/tiny/p}{0.196}
\nvdef{sig/cnn/p}{0.386}
\nvdef{sig/tinier/p}{0.495}
\nvdef{sig/yes/names}{LITEWAY-Light, LITEWAY, and MLP-HAR}
\nvdef{sig/no/n}{4}
\nvdef{full/ms/max}{598}
\nvdef{full/ms/min}{7.0}
\nvdef{full/arena/min}{4.5}
\nvdef{full/arena/max}{120.8}
\nvdef{full/flash/kb/min}{130.8}
\nvdef{full/flash/kb/max}{234.6}
\nvdef{pareto/latency/front}{the random forest, CNN-HAR, and MicroHAR}
\nvdef{pareto/ram/front}{the random forest, CNN-HAR, and MicroHAR}
\nvdef{pareto/flash/front}{CNN-HAR and MicroHAR}
\nvdef{macrank/rho}{0.91}
\nvdef{macrank/pairs/n}{227}
\nvdef{macrank/pairs/wrong}{21}
\nvdef{macrank/pairs/wrong/lw}{12}
\nvdef{pareto/models/n}{8}
\nvdef{board/arena/kb}{449}
\nvdef{board/budget/s}{1.5}

\nvdef{mcu/clock}{128}
\nvdef{mcu/runs}{9}
\nvdef{mcu/grid/n}{1{,}088}
\nvdef{mcu/val/full/n}{16}
\nvdef{mcu/val/full/err/lo}{$-$5.3}
\nvdef{mcu/val/full/err/hi}{$-$1.9}
\nvdef{mcu/val/full/abserr/max}{5.3}
\nvdef{mcu/val/lwfold/n}{15}
\nvdef{mcu/val/lwfold/err/lo}{$-$7.8}
\nvdef{mcu/val/lwfold/err/hi}{$-$0.5}
\nvdef{mcu/val/lw/n}{15}
\nvdef{mcu/val/lw/err/lo}{$-$14.7}
\nvdef{mcu/val/lw/err/hi}{$-$10.0}
\nvdef{mcu/val/cnn/n}{8}
\nvdef{mcu/val/cnn/err/lo}{+0.1}
\nvdef{mcu/val/cnn/err/hi}{+0.8}
\nvdef{mcu/heldout/n}{994}
\nvdef{mcu/val/models/n}{54}
\nvdef{mcu/val/total/mederr}{4.5}
\nvdef{mcu/val/op/mederr}{4.5}
\nvdef{mcu/val/mac/mederr}{46}
\nvdef{mcu/val/mac/maxerr}{327}
\nvdef{mcu/k/conv/position}{934}
\nvdef{mcu/k/conv/cpm/median}{5.7}
\nvdef{mcu/k/conv1x1/cpm/median}{9.2}
\nvdef{mcu/k/dwmult1/cpm/median}{40.9}
\nvdef{mcu/k/dwmult4ktime/n}{103}
\nvdef{mcu/k/add/elem}{127}
\nvdef{mcu/ex/macratio}{3.1}
\nvdef{mcu/ex/msratio}{1.09}
\nvdef{mcu/probe/pamap2/mult6/ms}{8.5}
\nvdef{mcu/probe/pamap2/mult8/ms}{2.7}
\nvdef{mcu/probe/reducemax/ratio}{12}
\nvdef{mcu/lw/uci_har/ms}{43.0}
\nvdef{mcu/lw/uci_har/ops}{25}
\nvdef{mcu/lw/uci_har/projection/time}{4}
\nvdef{mcu/lw/uci_har/projection/macs}{45}
\nvdef{mcu/lw/uci_har/dwaxis/time}{58}
\nvdef{mcu/lw/uci_har/dwaxis/macs}{33}
\nvdef{mcu/lw/uci_har/shortcuts/time}{21}
\nvdef{mcu/lw/uci_har/shortcuts/macs}{7}
\nvdef{mcu/lw/uci_har/adds/time}{13}
\nvdef{mcu/lw/pamap2/ms}{462.7}
\nvdef{mcu/lw/cpm/min}{26.8}
\nvdef{mcu/lw/cpm/max}{32.3}
\nvdef{mcu/mh/stem1/err}{4}
\nvdef{mcu/tflm/mh/over/min}{2.2}
\nvdef{mcu/tflm/mh/over/max}{2.4}
\nvdef{mcu/tflm/lw/over/min}{2.7}
\nvdef{mcu/tflm/lw/over/max}{3.5}
\nvdef{mcu/tflite/full/ops/min}{21}
\nvdef{mcu/tflite/full/ops/max}{24}
\nvdef{mcu/tflite/lwfold/ops/min}{60}
\nvdef{mcu/tflite/lwfold/ops/max}{61}
\nvdef{mcu/tflm/lw/hapt/ms}{93.7}
\nvdef{mcu/tflm/lwfold/late}{UMAFall}
\nvdef{mcu/tflm/lwfold/uma_fall/ms}{1{,}571.7}
\nvdef{mcu/tflm/cnn/fit/n}{8}
\nvdef{mcu/rf/ms/min}{0.36}
\nvdef{mcu/rf/ms/max}{15.3}
\nvdef{mcu/rf/model/min}{50}
\nvdef{mcu/rf/model/max}{399}
\nvdef{mcu/tflm/lwfull/late}{UMAFall and PAMAP2}
\nvdef{mcu/mem/lw/over/min}{7.0}
\nvdef{mcu/mem/lw/over/max}{10.4}
\nvdef{mcu/mem/lw/share/min}{31}
\nvdef{mcu/mem/lw/share/max}{98}
\nvdef{mcu/mem/tinier/over/min}{62.9}
\nvdef{mcu/mem/tinier/over/max}{179.0}
\nvdef{mcu/mem/tinier/share/max}{28}
\nvdef{mcu/mem/tinier/ops/min}{647}
\nvdef{mcu/mem/tinier/ops/max}{1531}

\nvdef{arch/ex/act/peak}{4{,}104}
\nvdef{arch/ex/block/full/paramratio}{3.1}
\nvdef{arch/ex/classifier/macs}{0.8k}
\nvdef{arch/ex/classifier/ms}{0.03}
\nvdef{arch/ex/classifier/params}{780}
\nvdef{arch/ex/cnn/fusion/params}{72{,}000}
\nvdef{arch/ex/cnn/macs}{9.35M}
\nvdef{arch/ex/cnn/ms}{256}
\nvdef{arch/ex/cnn/params}{90.0k}
\nvdef{arch/ex/extra0/macs}{54.7k}
\nvdef{arch/ex/extra0/ms}{2.9}
\nvdef{arch/ex/extra0/params}{320}
\nvdef{arch/ex/extra1/macs}{54.7k}
\nvdef{arch/ex/extra1/ms}{2.9}
\nvdef{arch/ex/extra1/params}{320}
\nvdef{arch/ex/fusion/macs}{10.9k}
\nvdef{arch/ex/fusion/ms}{1.2}
\nvdef{arch/ex/fusion/params}{288}
\nvdef{arch/ex/lw/macs}{196.3k}
\nvdef{arch/ex/lw/ms}{33.0}
\nvdef{arch/ex/lw/params}{2{,}235}
\nvdef{arch/ex/lw/projection/params}{1{,}152}
\nvdef{arch/ex/mh/macs}{207.2k}
\nvdef{arch/ex/mh/ms}{16.3}
\nvdef{arch/ex/mh/params}{2{,}100}
\nvdef{arch/ex/mixing/params}{960}
\nvdef{arch/ex/old/shortcuts/share}{40}
\nvdef{arch/ex/pool/ms}{0.10}
\nvdef{arch/ex/ratio/ms}{0.49}
\nvdef{arch/ex/stem1/macs}{13.5k}
\nvdef{arch/ex/stem1/ms}{3.3}
\nvdef{arch/ex/stem1/params}{20}
\nvdef{arch/ex/stem2/full/added}{12}
\nvdef{arch/ex/stem2/macs}{17.8k}
\nvdef{arch/ex/stem2/ms}{2.9}
\nvdef{arch/ex/stem2/params}{52}
\nvdef{arch/ex/stems/share}{38}
\nvdef{arch/ex/strided0/macs}{54.7k}
\nvdef{arch/ex/strided0/ms}{2.9}
\nvdef{arch/ex/strided0/params}{320}
\nvdef{arch/r/few}{4}
\nvdef{arch/r/n/2}{2}
\nvdef{arch/r/n/4}{14}
\nvdef{arch/uci_har/lw/projection/share}{57}

\nvdef{act/full/static/mean}{$-0.5$}
\nvdef{act/full/periodic/mean}{$+1.7$}
\nvdef{act/full/transition/mean}{$+6.2$}
\nvdef{act/full/fall/mean}{$+0.7$}
\nvdef{act/leftout/n}{42}
\nvdef{act/model/random-forest/static}{90.5}
\nvdef{act/model/cnn-har/transition}{64.9}
\nvdef{act/model/cnn-har/fall}{51.2}
\nvdef{act/model/full/periodic}{85.0}

\nvdef{abl/attention/delta}{$+0.5$}
\nvdef{abl/attention/delta/quiet}{$+0.2$}
\nvdef{abl/attention/fall}{$-0.3$}
\nvdef{abl/attention/flash}{1.11}
\nvdef{abl/attention/ms}{1.04}
\nvdef{abl/attention/periodic}{$+0.5$}
\nvdef{abl/attention/ram}{1.08}
\nvdef{abl/direct/flash}{0.99}
\nvdef{abl/direct/ms}{1.29}
\nvdef{abl/direct/ms/max}{1.45}
\nvdef{abl/direct/ms/min}{1.16}
\nvdef{abl/direct/ram}{0.97}
\nvdef{abl/long/delta}{$-0.8$}
\nvdef{abl/long/fall}{$-2.5$}
\nvdef{abl/long/losses}{10}
\nvdef{abl/long/ms}{0.96}
\nvdef{abl/long/transition}{$-0.9$}
\nvdef{abl/mixing/delta}{$-1.0$}
\nvdef{abl/mixing/flash}{1.11}
\nvdef{abl/mixing/losses}{11}
\nvdef{abl/mixing/ms}{0.79}
\nvdef{abl/mixing/n}{16}
\nvdef{abl/mixing/params}{0.69}
\nvdef{abl/mixing/ram}{1.25}
\nvdef{abl/r8/delta}{$-0.2$}
\nvdef{abl/r8/losses}{4}
\nvdef{abl/r8/ms}{1.06}
\nvdef{abl/r8/n}{7}
\nvdef{abl/r8/params}{1.63}
\nvdef{abl/r8/wins}{3}
\nvdef{abl/short/delta}{$-1.7$}
\nvdef{abl/short/fall}{$-2.9$}
\nvdef{abl/short/losses}{14}
\nvdef{abl/short/ms}{0.63}
\nvdef{abl/short/n}{16}
\nvdef{abl/short/ram}{0.89}
\nvdef{abl/short/transition}{$-2.6$}

\AtBeginDocument{%
  }

\begin{document}

\makeatletter
\def\@titlefont{\fontsize{17.28}{21}\selectfont\sffamily\bfseries}
\def\@authorfont{\fontsize{12}{14}\selectfont\sffamily}
\def\@affiliationfont{\fontsize{10}{12}\selectfont\normalfont}
\makeatother
\title[MicroHAR]{MicroHAR: Kernel-Aware Design for Efficient Human Activity Recognition on Resource-Constrained Microcontrollers}

\author{Maximilian Burzer$^1$, Tobias King$^1$, Till Riedel$^1$, Michael Beigl$^1$, Tobias R{\"o}ddiger$^2$}
\affiliation{%
  \institution{$^1$Karlsruhe Institute of Technology, Karlsruhe, Germany \quad $^2$IPAI Foundation gGmbH, Heilbronn, Germany}
  \country{}
}
\email{\{maximilian.burzer,tobias.king,till.riedel,michael.beigl\}@kit.edu, tobias.roeddiger@ipai-foundation.ai}
\renewcommand{\shortauthors}{Burzer et al.}

\begin{abstract}
Human activity recognition (HAR) on the microcontrollers (MCUs) of wearable devices needs models that are accurate yet small and fast, as latency also sets the energy per inference.
Such models are typically designed to minimize multiply--accumulate operations (MACs), assuming fewer MACs mean lower latency.
In practice, profiling int8 CMSIS-NN kernels on the Arm Cortex-M33 of an nRF5340 shows that this assumption does not hold, because the cost per MAC depends on the kernel and the shape of each layer, so that operators with few MACs can dominate the latency of a model.
We therefore build a cost model of these kernels that predicts the kernel latency of unseen models with a median error of \nv{mcu/val/total/mederr}\,\%, against \nv{mcu/val/mac/mederr}\,\% for MACs.
Guided by it, we design MicroHAR, a convolutional architecture of optimized kernels that views each window at two time scales, for brief and sustained patterns.
On \nv{n/datasets} datasets, MicroHAR matches the most accurate of seven baselines, \nv{mean/best/model}, in macro-F1 (\nv{mean/full/f1} against \nv{mean/best/f1}\,\%), with \nv{gmfull/tinier/latency}$\times$ lower measured latency and \nv{gmfull/tinier/ram}$\times$ lower peak RAM, and is \nv{gmfull/lw/latency}$\times$ faster on the board than the fastest neural baseline, LITEWAY-Light, at a higher macro-F1 (\nv{mean/full/f1} against \nv{mean/lw/f1}\,\%).
Kernel costs, not MACs, should thus guide MCU model design.
We release all code, firmware, and measurements.
\end{abstract}



\maketitle

\section{Introduction}
\label{sec:introduction}

Human activity recognition (HAR) infers what a person is doing, such as walking, climbing stairs, or falling, from the signals of wearable sensors, and supports health monitoring, rehabilitation, fall detection, and sports tracking~\cite{bulling2014tutorial,lara2012survey}.
Neural networks are the most accurate classifiers of these signals~\cite{wang2019deep}, and running them on the wearable avoids sending raw data over the radio, which saves energy and keeps the data private~\cite{banbury2020tinyml}.
The microcontroller (MCU) of a wearable, however, offers only a few hundred kilobytes of memory, must classify each window before the next one arrives~\cite{tinierhar,harena}, and spends energy for as long as it computes~\cite{harena}.
Wearables therefore rely on compact models, and the line from TinyHAR~\cite{tinyhar} through TinierHAR~\cite{tinierhar} to LITEWAY~\cite{liteway} cuts parameters and multiply--\allowbreak{}accumulate operations (MACs), assuming fewer MACs mean lower latency.

We challenge this assumption and show that reducing MACs is the wrong optimization target for an MCU.
MCU runtimes execute a model as a sequence of \emph{kernels}, library functions that each compute one type of layer, such as the optimized kernels of CMSIS-NN~\cite{cmsisnn} for Arm Cortex-M cores.
Their cost per MAC varies by an order of magnitude with the type and shape of a layer, because only part of the kernel code uses the SIMD instructions of the core.
A sensor fusion on 52 channels, for example, takes \nv{mcu/probe/pamap2/mult6/ms}\,ms with six filters per feature map but only \nv{mcu/probe/pamap2/mult8/ms}\,ms with eight, which need more MACs but run on a faster path of the kernel.
Similarly, in LITEWAY-Light~\cite{liteway}, one of the fastest small HAR models on an MCU~\cite{harena}, the sensor-fusion projection performs \nv{mcu/lw/uci_har/projection/macs}\,\% of the MACs but takes only \nv{mcu/lw/uci_har/projection/time}\,\% of the latency.
We therefore ask how to design an accurate HAR model from kernels and shapes that an MCU executes efficiently, and how much latency and memory this saves.

To address this, we present MicroHAR, a convolutional HAR architecture for MCUs.
It builds every layer from optimized kernels, shares its temporal filters across sensor channels, fuses the channels only once, and reads its encoder at two depths, a short view for brief events and a long view for sustained patterns, which multi-scale architectures obtain only with parallel branches at extra cost~\cite{tang2023multiscale,rajasekaran2022mstcn}.
We deploy MicroHAR and seven baselines on an nRF5340 MCU (Arm Cortex-M33 at \nv{mcu/clock}\,MHz) and evaluate them on \nv{n/datasets} datasets.
MicroHAR matches the most accurate baseline, \nv{mean/best/model}, in mean macro-F1 on held-out subjects (\nv{mean/full/f1} against \nv{mean/best/f1}\,\%), with \nv{gmfull/tinier/latency}$\times$ lower latency and \nv{gmfull/tinier/ram}$\times$ lower peak RAM, and it is \nv{gmfull/lw/latency}$\times$ faster on the board than the fastest neural baseline, LITEWAY-Light, at a higher macro-F1 (\nv{mean/lw/f1}\,\%).
In summary, our contributions are as follows:
\begin{enumerate}
  \item \textbf{MicroHAR.} A new state of the art for efficient HAR on MCUs and, to the best of our knowledge, the first hand-designed HAR architecture whose design rules are derived from the measured cost of the kernels that the runtime executes, rather than from MACs.
  \item \textbf{Kernel cost model.} A latency model of the int8 CMSIS-NN kernels on an Arm Cortex-M33 that predicts the kernel latency of unseen models with a median error of \nv{mcu/val/total/mederr}\,\%, against \nv{mcu/val/mac/mederr}\,\% for a MAC count.
  \item \textbf{Evaluation.} A comparison with seven baselines on \nv{n/datasets} datasets in FP32 and int8 macro-F1 and in the measured latency, peak RAM, and flash of complete deployments, with ablations and all code, firmware, and measurements released\footnote{\url{https://github.com/maxbrzr/micro-har}}.
\end{enumerate}

\section{Background and Related Work}
\label{sec:related}

This section reviews how HAR architectures evolved (\autoref{sec:rw-models}), how they are deployed and measured on MCUs (\autoref{sec:rw-deploy}), and how our approach relates to hardware-aware architecture design (\autoref{sec:rw-hw}).

\subsection{Lightweight HAR Architectures}
\label{sec:rw-models}
Early HAR systems classified hand-crafted features with classical learners such as random forests~\cite{lara2012survey,bulling2014tutorial}, which still run at a fraction of the cost of neural networks~\cite{harena}.
Convolutional networks then learned the features from the raw signals, recognized activities more accurately, and became the standard~\cite{wang2019deep,chen2021deep}.
CNN-HAR~\cite{cnnhar} applies temporal convolutions with weights shared across sensor channels and fuses all channels once before classification, and DeepConvLSTM~\cite{deepconvlstm} adds recurrent layers on top.
Such architectures have tens of thousands to millions of parameters~\cite{harena}.

As recognition moved onto wearable devices, efficiency became a design objective~\cite{trotta2023optimizing}.
TinyHAR~\cite{tinyhar} matches DeepConvLSTM at a fraction of its size, and TinierHAR~\cite{tinierhar} needs 2.7$\times$ fewer parameters than TinyHAR with depthwise-separable convolutions~\cite{mobilenet}, which split a convolution into a per-map temporal filter and a $1 \times 1$ convolution that mixes the maps.
LITEWAY~\cite{liteway} returns to a fully convolutional design with attention pooling and is 3.9--9.5$\times$ smaller still, and SPECTRA~\cite{spectra} adds short-time Fourier features.
Each claims a better balance between accuracy and cost, with cost measured as parameters and MACs.

Under the common protocol of HARENA~\cite{harena}, however, CNN-HAR, one of the oldest and simplest of these architectures, remains among the most accurate, with a mean macro-F1 of 74.4\,\% over 29 datasets, 2.5 points above LITEWAY-Light.
Yet on the Cortex-M33 of an nRF5340, it took a median of 2.6\,s per 3\,s window, 25.9$\times$ the latency of LITEWAY-Light, and it fit the RAM and flash of the board on only 17 of the 29 datasets~\cite{harena}.
The two mark the ends of the trade-off, and MicroHAR is designed to combine them, drawing on the simple layout of CNN-HAR at a cost below that of LITEWAY-Light.

A separate line of work scales HAR models up instead, with foundation models that promise one pretrained model for many activities and users~\cite{bian2026foundation}.
These exceed what an MCU can run continuously and, like any HAR model, still need adapting to new users, devices, and placements~\cite{kawsar2026calibration,bayahar}.

\subsection{HAR Models on Microcontrollers}
\label{sec:rw-deploy}
To run on an MCU, a neural network trained in PyTorch~\cite{paszke2019pytorch} or TensorFlow~\cite{abadi2016tensorflow} is exported to a graph of operators and quantized to 8-bit integers (int8), which need a quarter of the memory of 32-bit floats and run several MACs per SIMD instruction~\cite{jacob2018quantization}.
A small runtime then calls one library function, a \emph{kernel}, for each operator, most commonly TensorFlow Lite Micro (TFLM)~\cite{tflm}, now LiteRT for Microcontrollers, or ExecuTorch~\cite{executorch} for PyTorch models.
On Arm Cortex-M cores, both pass supported operators to the int8 kernels of CMSIS-NN~\cite{cmsisnn,executorchcortexm}, which are optimized for the core, and run all others as portable reference code or in 32-bit floats.
Lupe~\cite{lupe} instead generates optimized code for a whole network on ultra-low-power MCUs, whereas we keep the standard kernels and adapt the architecture to them.

Three costs decide whether a model can be deployed.
Latency sets the energy per inference~\cite{harena} and must stay below the time until the next window arrives.
Peak RAM is the largest memory that activations and kernel buffers need at once, allocated by TFLM in one fixed buffer, the \emph{tensor arena}.
Flash holds the weights and the code.

Only recently have LITEWAY, SPECTRA, and HARENA measured small HAR models on MCUs~\cite{liteway,spectra,harena}.
LITEWAY did so in floating point, where TinierHAR and both LITEWAY variants spend 26 to 34 cycles per MAC and latency follows MACs~\cite{liteway}, which no longer holds under int8 (\autoref{sec:p-hardware}).
SPECTRA deployed int8 models with TFLM and had to replace recurrent layers that the runtime does not support, and, like MLP-HAR and JEAQ-HAR, reported int8 accuracy only for its own model~\cite{spectra,mlphar,jeaqhar}.
HARENA measured 16 neural architectures with untrained weights and found that MAC counts cannot replace measurements, as the MACs executed per second varied by a factor of 13~\cite{harena}.
All of these works measure finished architectures, and none uses the cost of single kernels to design one.

\subsection{Hardware-Aware Architecture Design}
\label{sec:rw-hw}
Hardware-aware neural architecture search (NAS) adds the cost on the device to the search objective~\cite{tan2019mnasnet}, and for MCUs, MCUNet~\cite{mcunet} co-designs the architecture and the inference engine.
nn-Meter~\cite{zhang2021nnmeter} predicts latency from the kernels that execute a model, and MicroNAS~\cite{micronas}, closest to our setting, searches time-series architectures for MCUs with a lookup table of operators measured on the device.

InstMeter~\cite{instmeter} derives the clock cycles of TFLM kernels from their instructions and predicts the energy and latency of whole models on four MCU cores, among them the Cortex-M33, more accurately than MACs.
These predictors serve as costs inside a search, which leaves open how the shape of a layer drives its cost and what this means for a designer.
Like them, we measure on the device, but we model the cost of a layer by its shape, with one term for each kind of work in the kernel, and turn the terms into design rules for a hand-designed architecture.

To the best of our knowledge, MicroHAR is the first hand-designed HAR architecture whose design rules are derived from the measured cost of the kernels that the runtime executes, rather than from MACs.

\section{MACs Mislead on Microcontrollers}
\label{sec:principles}
\label{sec:op-rules}

This section derives design rules for a small HAR architecture from the hardware it runs on and from the signals it classifies.
We show which layers the MCU runs fast (\autoref{sec:p-hardware}), model how the cost of a layer depends on its shape (\autoref{sec:op-measure}), and turn to the temporal patterns and channel combinations that the model must capture (\autoref{sec:p-signal}).
Each subsection ends with the rules that follow from it, seven in total (R1--R7), which \autoref{sec:method} turns into an architecture.

\subsection{Kernel-Aware Design}
\label{sec:p-hardware}
\label{sec:op-mapping}

\begin{figure}[b]
  \centering
  \includegraphics[width=\columnwidth]{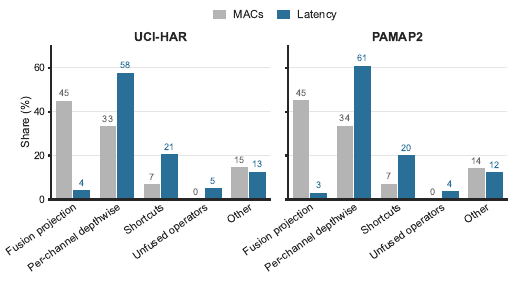}
  \caption{Share of MACs and latency per component of LITEWAY-Light on UCI-HAR~\cite{anguita2013public} (\nv{mcu/lw/uci_har/ms}\,ms) and PAMAP2~\cite{reiss2012pamap2} (\nv{mcu/lw/pamap2/ms}\,ms).
    Unfused: activations, transposes, and softmax without a fused kernel.}
  \Description{Two bar charts, UCI-HAR and PAMAP2. For each component of LITEWAY-Light, a gray bar shows
    its share of the MACs and a blue bar its share of the latency. The fusion projection has about 45 percent of
    the MACs but 3 to 4 percent of the latency, the per-channel depthwise convolutions about a third of the MACs but
    about 60 percent of the latency, and the shortcuts 7 percent of the MACs but about 20 percent of the latency.}
  \label{fig:liteway}
\end{figure}

The MCU decides which layers a model can afford, because under int8 each operator runs as a kernel with its own cost per MAC.
LITEWAY-Light~\cite{liteway}, one of the fastest small HAR models on an MCU~\cite{harena}, shows how large these differences are.
\label{sec:op-liteway}
We measure each of the \nv{mcu/lw/uci_har/ops} int8 operators of the released LITEWAY-Light on an Arm Cortex-M33 with TFLM and CMSIS-NN and compare each component's share of the MACs with its share of the latency (\autoref{fig:liteway}).
On UCI-HAR~\cite{anguita2013public}, its sensor-fusion projection holds \nv{arch/uci_har/lw/projection/share}\,\% of the parameters and performs \nv{mcu/lw/uci_har/projection/macs}\,\% of the MACs but takes only \nv{mcu/lw/uci_har/projection/time}\,\% of the latency.
Instead, most of the time goes to the depthwise convolutions over each sensor channel, with \nv{mcu/lw/uci_har/dwaxis/time}\,\% of the latency for \nv{mcu/lw/uci_har/dwaxis/macs}\,\% of the MACs, and to the residual shortcuts, with \nv{mcu/lw/uci_har/shortcuts/time}\,\% for \nv{mcu/lw/uci_har/shortcuts/macs}\,\%, of which their additions alone take \nv{mcu/lw/uci_har/adds/time}\,\%.
Overall, LITEWAY-Light runs at \nv{mcu/lw/cpm/min}--\nv{mcu/lw/cpm/max} cycles per MAC on four datasets, several times the \nv{mcu/k/conv/cpm/median} of a regular convolution (\autoref{fig:kernels}a).
Its peak RAM is also set by operators that MAC counts ignore, a LeakyReLU that stays in floating point while a shortcut keeps another output in memory, which together take \nv{mcu/mem/lw/share/min} to \nv{mcu/mem/lw/share/max}\,\% of its tensor arena (\autoref{sec:deploy-memory}).
The cost of each layer thus depends on whether it has a fast kernel at all, discussed next, and on its shape.

\paragraph{Kernel support}
Small choices, such as the activation function or the number of filters per map, decide which kernel a layer runs on, which its MAC count does not reveal.
CMSIS-NN has \emph{optimized} kernels, written for the SIMD instructions of the core, for most layers, and BatchNorm and ReLU cost nothing, because they are folded into the preceding kernel.
LeakyReLU, ELU, GELU, reductions over an axis, and transposes, however, have no CMSIS-NN kernel and fall back to \emph{reference} code (\autoref{tab:operators}), and a depthwise convolution leaves its fast path for a generic loop unless each input map has one filter or a multiple of four.
A sensor fusion can thus be faster with eight filters per map than with six, and the same maximum over time is \nv{mcu/probe/reducemax/ratio}$\times$ slower as a reduction, which lacks a CMSIS-NN kernel, than as a max pooling.
As a result, a model designed for fewer MACs can end up being slower.

\label{sec:op-findings}
\paragraph{Rules}
The kernel support and LITEWAY-Light's profile lead to three design rules.
\emph{Optimized kernels only} (R1): a layer should be free or have an optimized kernel, with a shape that keeps it on the fast path.
\emph{No operators without MACs} (R2): residual additions, unfused activations, and parallel branches should be spent only where they clearly improve accuracy.
An addition costs \nv{mcu/k/add/elem} cycles per element, as much as a convolution of the same output size.
\emph{Parameters where they buy accuracy} (R3): every weight costs flash, yet LITEWAY-Light spends \nv{arch/uci_har/lw/projection/share}\,\% of its parameters on one fusion projection, so more parameters belong only where they raise accuracy.

\subsection{Kernel Cost Model}
\label{sec:op-measure}

\begin{figure}[t]
  \centering
  \begin{tikzpicture}[font=\scriptsize, >={Stealth[length=3pt]}]
    \def\w{0.4}\def\dx{0.19}\def\dy{0.15}
    \pgfmathsetmacro{\W}{8*\w}\pgfmathsetmacro{\H}{3*\w}
    \foreach \k in {0,...,3}{
      \fill[blue!25] ({5*\w+\k*\dx},{\H+\k*\dy}) -- ++(\w,0) -- ++(\dx,\dy) -- ++(-\w,0) -- cycle;}
    \fill[blue!60] (5*\w,2*\w) rectangle (6*\w,\H);
    \draw[black!55] (0,0) grid[step=\w] (\W,\H);
    \foreach \i in {0,...,8} \draw[black!55] ({\i*\w},\H) -- ++({4*\dx},{4*\dy});
    \foreach \k in {0,...,4} \draw[black!55] ({\k*\dx},{\H+\k*\dy}) -- ++(\W,0);
    \foreach \j in {0,...,3} \draw[black!55] (\W,{\j*\w}) -- ++({4*\dx},{4*\dy});
    \foreach \k in {0,...,4} \draw[black!55] ({\W+\k*\dx},{\k*\dy}) -- ++(0,\H);
    \draw[blue!70!black, thick] (5*\w,2*\w) -- (6*\w,2*\w) -- (6*\w,\H) -- ++({4*\dx},{4*\dy}) -- ++(-\w,0)
      -- (5*\w,\H) -- cycle;
    \draw[->] (0,-0.12) -- node[below=-1pt] {time steps $T$} (\W,-0.12);
    \draw[->] (-0.12,0) -- node[left, align=right] {sensor\\channels $C$} (-0.12,\H);
    \draw[->] ({\W+4*\dx+0.12},{4*\dy-0.05}) -- node[right=3pt, pos=0.3] {maps $m$} ({\W+0.12},-0.05);
    \node[align=center, anchor=south, text=blue!70!black] (pl) at ({5.5*\w+2*\dx},{\H+4*\dy+0.35})
      {output position: one time step of one channel, all $m$ maps};
    \draw[blue!70!black] (pl.south) -- ({5.5*\w+2*\dx},{\H+2*\dy});
    \node[align=left, anchor=west, text=blue!70!black] (el) at ({\W+4*\dx+0.75},{\H+0.05}) {element:\\one value};
    \draw[blue!70!black] (el.west) -- (5.75*\w,2.5*\w);
    \begin{scope}[yshift=-1.4cm, node distance=3mm,
        box/.style={draw, rounded corners=2pt, align=center, minimum height=10.5mm, inner sep=2pt, text width=20mm},
        term/.style={below=0.8mm, text=black!65}]
      \node[box] (m) at ({(\W+4*\dx)/2},0) {multiply--\\accumulate};
      \node[box, left=of m] (g) {gather inputs, load filter, requantize};
      \node[box, right=of m] (r) {write the\\outputs};
      \draw[->] (g) -- (m);
      \draw[->] (m) -- (r);
      \node[term] at (g.south) {per position: $a \cdot P$};
      \node[term] at (m.south) {per MAC: $b \cdot M$};
      \node[term] at (r.south) {per element: $c \cdot E$};
      \node[anchor=south west, inner sep=0pt] at (g.north west) [yshift=2pt] {For each output position, the kernel does:};
    \end{scope}
  \end{tikzpicture}
  \caption{How a CMSIS-NN kernel computes a layer, one output position after another (outlined) with $m$ output elements each (dark: one).
    Each step is one term of \autoref{eq:latency}, plus a fixed cost $f$ per call.}
  \Description{A grid of 8 time steps by 3 sensor channels with 4 feature maps in depth. One column through all maps
    at one time step and sensor channel is highlighted as an output position, and one cell of it as an element. Below,
    three boxes show the work per position and its term of the cost model: gathering inputs, loading the filter, and
    requantizing per position, multiply-accumulates per MAC, and writing outputs per element.}
  \label{fig:position}
\end{figure}
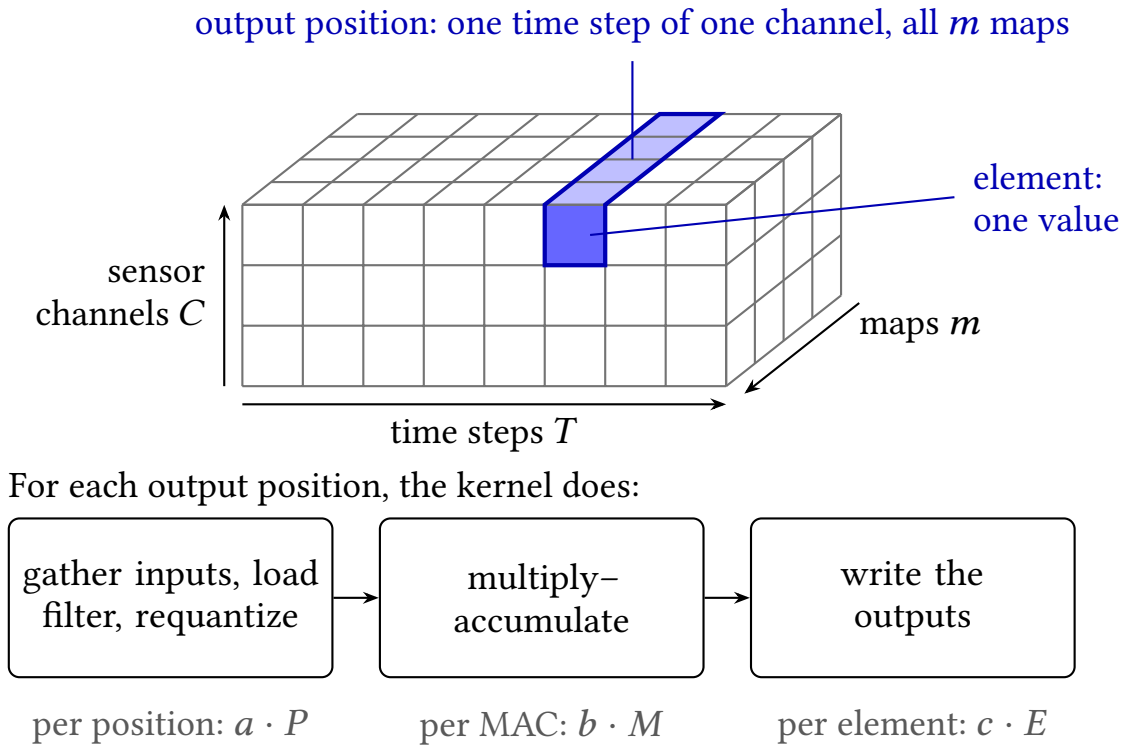

\begin{figure}[t]
  \centering
  \includegraphics[width=\columnwidth]{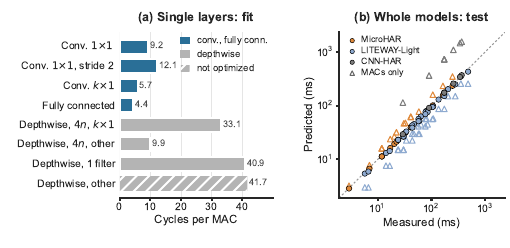}
  \caption{(a) Measured cost per MAC of single layers, median over the \nv{mcu/grid/n} shapes that the cost model is fitted on.
    (b) Kernel latency of unseen models, predicted by \autoref{eq:latency} (points) and from MACs with one fitted cost per MAC (triangles), against measurement.}
  \Description{Left, a horizontal bar chart of measured cycles per MAC of single layers, with the only non-optimized kernel hatched: about 4 to 12 for convolutions and
    fully connected layers, 10 for depthwise convolutions with a multiple of four filters, 33 for those with a kernel
    along time, and about 41 for the other depthwise convolutions. Right, a log-log scatter plot of predicted against measured latency of
    MicroHAR, LITEWAY-Light, and CNN-HAR, with all points close to the identity line.}
  \label{fig:kernels}
\end{figure}

The rules so far say which kernels to use, but not how their cost depends on the shape of a layer.
To compare design options without deploying them, we time \nv{mcu/grid/n} single layers on the board, with shapes that span those of small HAR models (\autoref{sec:app-board}), and fit a simple cost model to them (\autoref{fig:kernels}a).
A kernel visits the output one \emph{position} at a time, one time step of one sensor channel, and computes all output values, or \emph{elements}, there (\autoref{fig:position}).
Per position, it gathers the inputs, loads the filter, and requantizes the results, that is, rescales the 32-bit accumulators back to int8.
This work does not depend on the MACs per position, so we model the cycles of a layer as
\begin{equation}
  \text{cycles} = f + a \cdot P + b \cdot M + c \cdot E,
  \label{eq:latency}
\end{equation}
a fixed cost $f$ per call plus a cost $a$ per output position $P$, $b$ per MAC $M$, and $c$ per output element $E$, in the order of \autoref{fig:position}.
We fit the non-negative coefficients per kernel by least squares on the relative error (\autoref{eq:fit}, \autoref{tab:kernels}).
Unlike a lookup table or a learned predictor~\cite{zhang2021nnmeter,micronas}, every term is a cost the kernel pays, so the coefficients explain why a layer is slow, not only how slow it is.
On three whole architectures it never saw, MicroHAR, LITEWAY-Light, and CNN-HAR, the model predicts the latency of their kernels with a median error of \nv{mcu/val/total/mederr}\,\%, and of at most \nv{mcu/val/full/abserr/max}\,\% for MicroHAR, accurate enough to choose between designs before deploying any (\autoref{fig:kernels}b, \autoref{sec:app-validation}).
A MAC count, even with one cost per MAC fitted on the same models, errs by a median of \nv{mcu/val/mac/mederr}\,\% and by up to \nv{mcu/val/mac/maxerr}\,\%, overestimating MicroHAR and CNN-HAR and underestimating LITEWAY-Light.

\paragraph{Rules}
The measured and fitted costs (\autoref{fig:kernels}a, \autoref{tab:kernels}) lead to two more rules.
\emph{Many inputs per output} (R4): prefer layers in which each output combines many inputs, because they amortize the work per position.
A MAC costs \nv{mcu/k/conv/cpm/median} cycles in a temporal convolution and \nv{mcu/k/conv1x1/cpm/median} in a $1 \times 1$ convolution, but \nv{mcu/k/dwmult1/cpm/median} in a depthwise convolution, which has too few inputs per output, so a depthwise-separable block on eight maps needs \nv{mcu/ex/macratio}$\times$ fewer MACs than a full convolution but is only \nv{mcu/ex/msratio}$\times$ faster.
Depthwise-separable convolutions thus largely lose their saving in MACs on the MCU, while their saving in parameters remains.
\emph{Few output positions} (R5): shorten the time axis early, because each position costs \nv{mcu/k/conv/position} cycles in a convolution, whatever its MACs, and fewer positions also shrink the largest activations and thus peak RAM.
Small HAR models, which process every sensor channel separately at full temporal resolution with few maps, are exactly where these costs dominate.
These rules say what a design costs, but not what it must compute, which the activity signal decides.

\subsection{Time Scales and Sensor Channels}
\label{sec:p-signal}
HAR datasets mix activities whose patterns last for very different times.
Static postures such as sitting produce a nearly constant signal, and locomotion such as walking a periodic pattern that repeats with every step.
Postural transitions such as sit-to-stand and events such as falls are brief and occur once at an arbitrary position in the window, as in HAPT~\cite{reyesortiz2016hapt}, UniMiB-SHAR~\cite{micucci2017unimib}, UMAFall~\cite{casilari2017umafall}, and UP-Fall~\cite{martinez2019upfall}.
Studies of window length accordingly found that no single length suits all activities~\cite{banos2014window,fida2015window,reyesortiz2016hapt}.

A convolutional encoder sees a pattern through its receptive field, the span of input samples that one of its outputs depends on.
Brief events are best detected with a short receptive field, before their sharp response is averaged with the surrounding signal, whereas periodic patterns need a receptive field that spans at least one cycle.
A small model that classifies from a single depth of its encoder has to choose between the two, and because small models shorten the time axis early to save cost (\emph{few output positions}, R5), they tend to favor the long receptive field.
Multi-scale HAR architectures resolve this with parallel branches~\cite{tang2023multiscale,rajasekaran2022mstcn}, but every branch adds operators and keeps its input in memory until the branches are joined, which \emph{no operators without MACs} (R2) discourages.
Since deeper layers build on shallower ones, a single encoder can instead serve both time scales at little extra cost if the classifier reads it at two depths, a \emph{short view} for brief events and a \emph{long view} for sustained patterns.

The signal also shapes how sensor channels should be combined.
A movement appears on several channels with a similar temporal shape, so the same temporal filters can serve every channel, and the channels need to be fused only once their temporal features are formed.
All our neural baselines except MLP-HAR~\cite{mlphar} follow this pattern~\cite{cnnhar,tinyhar,tinierhar,liteway}.
Few fused outputs suffice, as LITEWAY-Light with only 16 came within 2.5 points of the macro-F1 of CNN-HAR with 400~\cite{harena}, plausibly because the axes of one sensor, and sensors on the same body part, are largely redundant.

\paragraph{Rules}
The signal leads to two design rules.
\emph{Short and long view} (R6): classify from two depths of one encoder, a short view for brief events and a long view for sustained patterns.
\emph{One late fusion} (R7): share the temporal filters across sensor channels and fuse the channels once, after the encoder, into a few combinations per feature map.

\section{The MicroHAR Architecture}
\label{sec:method}

This section turns the rules of \autoref{sec:principles} into an architecture.
MicroHAR is inspired by the simple layout of CNN-HAR~\cite{cnnhar}, a temporal encoder shared by all sensor channels, one late sensor fusion, and a maximum over time.
CNN-HAR's cost lies not in this layout but in convolutions with up to 50 maps at nearly full temporal resolution, so MicroHAR shrinks and strides the encoder, reads it at two depths, and builds every part from optimized kernels.
We give an overview (\autoref{sec:m-overview}), describe and motivate each component (\autoref{sec:m-stems}--\autoref{sec:m-head}), and explain how it scales with the input (\autoref{sec:m-scaling}) and maps to the runtime (\autoref{sec:m-deploy}).

\begin{table}[t]
  \caption{Design decisions, the rule of \autoref{sec:principles} each follows from, and the ablation testing it.}
  \label{tab:decisions}
  \footnotesize
  \setlength{\tabcolsep}{2pt}
  \begin{tabular*}{\linewidth}{@{\extracolsep{\fill}}llc@{}}
    \toprule
    Decision & Rule & Abl. \\
    \midrule
    ReLU only, max pooling           & optimized kernels only (R1)   & \ref{sec:abl-pooling} \\
    Fusion width $r \in \{2,4\}$     & optimized kernels only (R1)   & \ref{sec:abl-fusion} \\
    No shortcuts                     & no operators without MACs (R2) & -- \\
    Full mixing convolutions         & params.\ for accuracy (R3)    & \ref{sec:abl-full} \\
    Narrow encoder, small fusion     & params.\ for accuracy (R3)    & \ref{sec:abl-fusion} \\
    Two strided stems                & few output positions (R5)     & -- \\
    Channels folded into maps        & few output positions (R5)     & \ref{sec:abl-layout} \\
    Short and long view              & short and long view (R6)      & \ref{sec:abl-views} \\
    Shared encoder, one fusion       & one late fusion (R7)          & \ref{sec:abl-fusion} \\
    \bottomrule
  \end{tabular*}
\end{table}

\begin{table}[b]
  \caption{Cost of each MicroHAR block in the running example (3\,s at 50\,Hz, nine channels, 12 classes), with latency estimated by the cost model (\autoref{eq:latency}).
    DW $\times m$: depthwise convolution with $m$ filters per map.
    The latency of CNN-HAR is a lower bound, because its local response normalization has no CMSIS-NN kernel.}
  \label{tab:blocks}
  \footnotesize
  \setlength{\tabcolsep}{2pt}
  \begin{tabular*}{\linewidth}{@{\extracolsep{\fill}}lllrrr@{}}
    \toprule
    Block & Output & Kernels & Params & MACs & ms \\
    \midrule
    Stem 1                    & $4 \times 75 \times 9$     & DW $\times 4$               & \nv{arch/ex/stem1/params}      & \nv{arch/ex/stem1/macs}      & \nv{arch/ex/stem1/ms} \\
    Stem 2                    & $8 \times 38 \times 9$     & DW $\times 1$, $1{\times}1$ & \nv{arch/ex/stem2/params}      & \nv{arch/ex/stem2/macs}      & \nv{arch/ex/stem2/ms} \\
    Mixing, /2 $\to$ short    & $8 \times 19 \times 9$     & $5{\times}1$                & \nv{arch/ex/strided0/params}   & \nv{arch/ex/strided0/macs}   & \nv{arch/ex/strided0/ms} \\
    Mixing                    & $8 \times 19 \times 9$     & $5{\times}1$                & \nv{arch/ex/extra0/params}     & \nv{arch/ex/extra0/macs}     & \nv{arch/ex/extra0/ms} \\
    Mixing $\to$ long         & $8 \times 19 \times 9$     & $5{\times}1$                & \nv{arch/ex/extra1/params}     & \nv{arch/ex/extra1/macs}     & \nv{arch/ex/extra1/ms} \\
    Fusion, both views        & $2 \times (32 \times 19)$  & DW $\times 4$               & \nv{arch/ex/fusion/params}     & \nv{arch/ex/fusion/macs}     & \nv{arch/ex/fusion/ms} \\
    Max, both views           & $2 \times 32$              & max pooling                 & 0                              & 0                            & \nv{arch/ex/pool/ms} \\
    Linear                    & $12$                       & fully conn.                 & \nv{arch/ex/classifier/params} & \nv{arch/ex/classifier/macs} & \nv{arch/ex/classifier/ms} \\
    \midrule
    MicroHAR                  &                            &                             & \nv{arch/ex/mh/params}         & \nv{arch/ex/mh/macs}         & \nv{arch/ex/mh/ms} \\
    LITEWAY-Light~\cite{liteway} &                         &                             & \nv{arch/ex/lw/params}         & \nv{arch/ex/lw/macs}         & \nv{arch/ex/lw/ms} \\
    CNN-HAR~\cite{cnnhar}     &                            &                             & \nv{arch/ex/cnn/params}        & \nv{arch/ex/cnn/macs}        & $>$\nv{arch/ex/cnn/ms} \\
    \bottomrule
  \end{tabular*}
\end{table}

\subsection{Overview}
\label{sec:m-overview}

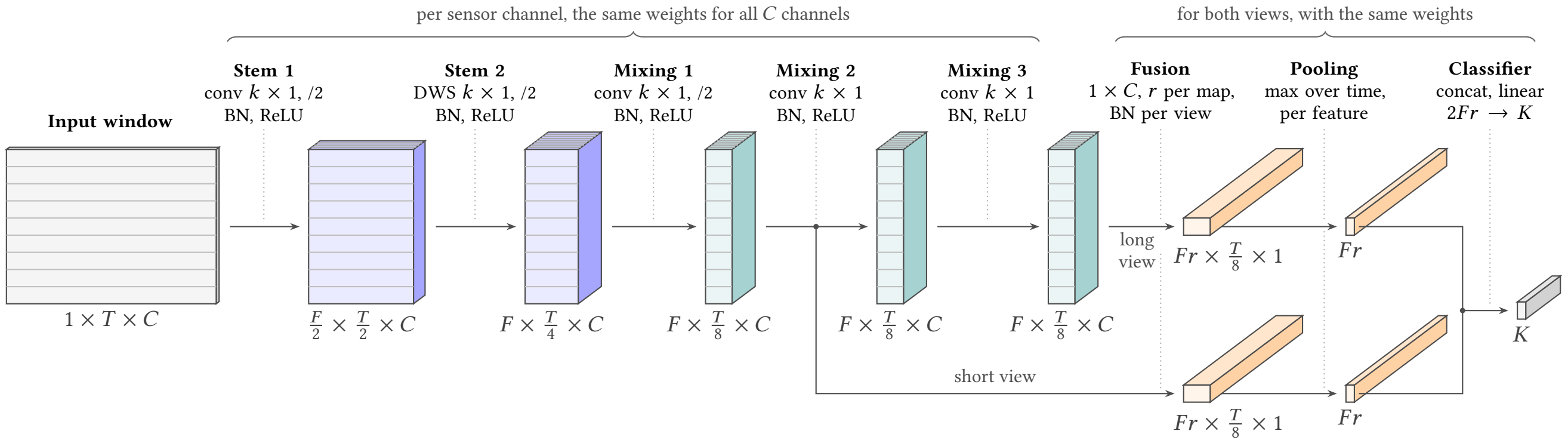
\begin{figure*}[t]
  \centering
  \begin{tikzpicture}[font=\scriptsize, >={Stealth[length=3pt]}]
    \def\st{0.0155}\def\sc{0.19}\def\mx{0.032}\def\my{0.024}
    \newcommand{\tensor}[7]{%
      \pgfmathsetmacro{\tw}{#4*\st}\pgfmathsetmacro{\th}{#5*\sc}%
      \pgfmathsetmacro{\dx}{#6*\mx}\pgfmathsetmacro{\dy}{#6*\my}%
      \pgfmathsetmacro{\xl}{#2}\pgfmathsetmacro{\yb}{#3-\th/2}%
      \pgfmathtruncatemacro{\nc}{#5-1}\pgfmathtruncatemacro{\nm}{#6-1}%
      \filldraw[draw=black!70, fill=#7!35] (\xl+\tw,\yb) -- ++(\dx,\dy) -- ++(0,\th) -- ++(-\dx,-\dy) -- cycle;
      \filldraw[draw=black!70, fill=#7!20] (\xl,\yb+\th) -- ++(\dx,\dy) -- ++(\tw,0) -- ++(-\dx,-\dy) -- cycle;
      \filldraw[draw=black!70, fill=#7!8] (\xl,\yb) rectangle ++(\tw,\th);
      \ifnum\nc>0 \foreach \j in {1,...,\nc}{\draw[black!25] (\xl,\yb+\j*\sc) -- ++(\tw,0);}\fi
      \ifnum\nm>0 \ifnum\nm<8 \foreach \j in {1,...,\nm}{\draw[black!35] (\xl+\j*\mx,\yb+\th+\j*\my) -- ++(\tw,0);}\fi\fi
      \coordinate (#1-w) at (\xl,#3);
      \pgfmathsetmacro{\ex}{ifthenelse(\dy<\th/2, \dx, 0)}%
      \coordinate (#1-e) at (\xl+\tw+\ex,#3);
      \coordinate (#1-n) at (\xl+\tw/2+\dx/2,\yb+\th+\dy);
      \coordinate (#1-s) at (\xl+\tw/2,\yb);
    }
    \tikzset{shp/.style={below, inner sep=2pt, text=black!75},
             op/.style={above, align=center, inner sep=1pt, font=\tiny, text width=19mm},
             arr/.style={->, black!70}}
    \newcommand{\oparrow}[3]{%
      \draw[arr] ($(#1-e)+(0.12,0)$) -- ($(#2-w)+(-0.1,0)$);
      \node[op] at ($($(#1-e)!0.5!(#2-w)$)+(0,1.1)$) {#3};
      \draw[black!30, densely dotted] ($($(#1-e)!0.5!(#2-w)$)+(0,1.08)$) -- ($($(#1-e)!0.5!(#2-w)$)+(0,0.05)$);
    }
    \tensor{in}{0}{0}{150}{9}{1}{gray}
    \tensor{s1}{3.35}{0}{75}{9}{4}{blue}
    \tensor{s2}{5.75}{0}{38}{9}{8}{blue}
    \tensor{m1}{7.75}{0}{19}{9}{8}{teal}
    \tensor{m2}{9.65}{0}{19}{9}{8}{teal}
    \tensor{m3}{11.55}{0}{19}{9}{8}{teal}
    \oparrow{in}{s1}{\textbf{Stem 1}\\conv $k \times 1$, /2\\BN, ReLU}
    \oparrow{s1}{s2}{\textbf{Stem 2}\\DWS $k \times 1$, /2\\BN, ReLU}
    \oparrow{s2}{m1}{\textbf{Mixing 1}\\conv $k \times 1$, /2\\BN, ReLU}
    \oparrow{m1}{m2}{\textbf{Mixing 2}\\conv $k \times 1$\\BN, ReLU}
    \oparrow{m2}{m3}{\textbf{Mixing 3}\\conv $k \times 1$\\BN, ReLU}
    \node[op, text width=20mm] at ($(in-n)+(-0.03,0.13)$) {\textbf{Input window}};
    \node[shp] at (in-s) {$1 \times T \times C$};
    \node[shp] at (s1-s) {$\frac{F}{2} \times \frac{T}{2} \times C$};
    \node[shp] at (s2-s) {$F \times \frac{T}{4} \times C$};
    \node[shp] at (m1-s) {$F \times \frac{T}{8} \times C$};
    \node[shp] at (m2-s) {$F \times \frac{T}{8} \times C$};
    \node[shp] at (m3-s) {$F \times \frac{T}{8} \times C$};
    \draw[decorate, decoration={brace, amplitude=3pt}, black!60] (2.45,2.05) --
      node[above=2pt, font=\tiny, text=black!70] {per sensor channel, the same weights for all $C$ channels} (11.45,2.05);
    \tensor{fl}{13.05}{0}{19}{1}{32}{orange}
    \tensor{fs}{13.05}{-1.85}{19}{1}{32}{orange}
    \tensor{pl}{14.85}{0}{6}{1}{32}{orange}
    \tensor{ps}{14.85}{-1.85}{6}{1}{32}{orange}
    \tensor{out}{16.75}{-0.93}{6}{1}{12}{gray}
    \coordinate (br) at ($(m1-e)!0.5!(m2-w)$);
    \fill[black!70] (br) circle (0.03);
    \draw[arr] (br) |- node[above, pos=0.75, font=\tiny, text=black!70] {short view} ($(fs-w)+(-0.1,0)$);
    \coordinate (fx) at ($($(m3-e)!0.5!(fl-w)$)+(0.22,0)$);
    \draw[arr] ($(m3-e)+(0.12,0)$) -- ($(fl-w)+(-0.1,0)$);
    \node[op] at ($(fx)+(0,1.1)$) {\textbf{Fusion}\\$1 \times C$, $r$ per map,\\BN per view};
    \draw[black!30, densely dotted] ($(fx)+(0,1.08)$) -- ($(fx)+(0,0.05)$);
    \node[below, font=\tiny, text=black!70, align=center, inner sep=1pt] at ($($(m3-e)!0.5!(fl-w)$)+(-0.04,-0.02)$) {long\\view};
    \coordinate (flback) at ($(fl-e)+(32*\mx,0)$);
    \coordinate (mx) at ($(flback)!0.5!(pl-w)$);
    \draw[arr] ($(fl-e)+(0.12,0)$) -- ($(pl-w)+(-0.1,0)$);
    \node[op] at ($(mx)+(0,1.1)$) {\textbf{Pooling}\\max over time,\\per feature};
    \draw[black!30, densely dotted] ($(mx)+(0,1.08)$) -- ($(mx)+(0,0.05)$);
    \draw[arr] ($(fs-e)+(0.12,0)$) -- ($(ps-w)+(-0.1,0)$);
    \coordinate (cat) at ($(pl-e)+(1.2,0)$);
    \draw[black!70] ($(pl-e)+(0.05,0)$) -| (cat |- out-w);
    \draw[black!70] ($(ps-e)+(0.05,0)$) -| (cat |- out-w);
    \fill[black!70] (cat |- out-w) circle (0.03);
    \draw[arr] (cat |- out-w) -- ($(out-w)+(-0.1,0)$);
    \coordinate (lin) at ($(cat |- out-w)!0.5!(out-w)$);
    \draw[black!30, densely dotted] ($(fx)+(0,-0.3)$) -- ($(fx |- fs-w)+(0,0.05)$);
    \draw[black!30, densely dotted] ($(mx)+(0,-0.05)$) -- ($(mx |- fs-w)+(0,0.05)$);
    \node[op, text width=14mm] at ($(lin |- 0,1.1)$) {\textbf{Classifier}\\concat, linear\\$2Fr \to K$\vphantom{p}};
    \draw[black!30, densely dotted] ($(lin |- 0,1.08)$) -- ($(lin)+(0,0.05)$);
    \draw[decorate, decoration={brace, amplitude=3pt}, black!60] ($(fx |- 0,2.05)+(-0.5,0)$) --
      node[above=2pt, font=\tiny, text=black!70] {for both views, with the same weights} ($(lin |- 0,2.05)+(0.5,0)$);
    \node[shp] at ($(fl-s)+(0.35,0)$) {$Fr \times \frac{T}{8} \times 1$};
    \node[shp] at ($(fs-s)+(0.35,0)$) {$Fr \times \frac{T}{8} \times 1$};
    \node[shp] at (pl-s) {$Fr$};
    \node[shp] at (ps-s) {$Fr$};
    \node[shp] at (out-s) {$K$};
  \end{tikzpicture}
  \caption{MicroHAR, drawn to scale for the running example ($T = 150$, $C = 9$, $r = 4$), with operations above the arrows and output shapes (maps $\times$ time steps $\times$ sensor channels) below the tensors.
    DWS: depthwise-separable convolution, /2: stride 2.}
  \Description{Six cuboids from left to right show the tensors of the encoder: the input window of T time steps by
    C sensor channels with one map, the Stem 1 output with F/2 maps and T/2 steps, the Stem 2 output with F maps and
    T/4 steps, and three mixing-block outputs with F maps and T/8 steps. The mixing blocks are full k by 1 convolutions. The output of the first mixing block branches down
    to a lower lane as the short view, the last one continues as the long view. Each view is fused into a flat tensor
    of F r maps by T/8 steps by one channel and reduced to F r values by a maximum over time, and a linear layer maps
    both to K class scores.}
  \label{fig:architecture}
\end{figure*}

MicroHAR maps a window of $T$ time steps and $C$ sensor channels to $K$ class scores (\autoref{fig:architecture}).
An encoder of two stems and three mixing blocks applies the same temporal filters to every sensor channel, widening its signal into feature maps while shortening the time axis.
The output of the first mixing block is the \emph{short view} and the final output the \emph{long view}.
Both views are fused across sensor channels with the same weights, reduced to their maximum over time, concatenated, and classified by one linear layer.
Every component follows from one of the rules of \autoref{sec:principles} (\autoref{tab:decisions}).
For a running example of 3\,s windows at 50\,Hz, nine channels, and 12 classes, \autoref{tab:blocks} lists each block's cost, and our cost model estimates MicroHAR's latency at \nv{arch/ex/ratio/ms}$\times$ that of LITEWAY-Light.

\subsection{Stems Without Shortcuts}
\label{sec:m-stems}
The two stems turn the raw signal of each sensor channel into feature maps.
Like every convolution before the fusion, they use $k \times 1$ kernels, which slide over time only and apply the same weights to every sensor channel.
We take $k = 5$, as in the first layers of all convolutional baselines~\cite{cnnhar,tinyhar,tinierhar,liteway}, and $F = 8$ maps, as in TinierHAR and both LITEWAY variants.
Stem~1 is a convolution from one to $F/2 = 4$ maps with stride 2, followed by batch normalization (BN)~\cite{batchnorm} and ReLU.
Because each sensor channel enters as a single map, it runs on the board as a depthwise convolution with four filters per channel (DW $\times 4$ in \autoref{tab:blocks}).
Stem~2 is a depthwise-separable convolution~\cite{mobilenet} with stride 2, a $k \times 1$ filter per map followed by a $1 \times 1$ convolution to $F = 8$ maps, BN, and ReLU.
Unlike the later mixing blocks, it stays depthwise-separable, because it runs on twice their time steps, where a full convolution would add an estimated \nv{arch/ex/stem2/full/added}\,\% to the latency of the whole model.
Both stems stride because they run where the window is longest, so the time axis is quartered before the mixing blocks start (\emph{few output positions}, R5), and they still take \nv{arch/ex/stems/share}\,\% of the estimated latency.

Neither stem has a residual shortcut, because its addition would run over one of the two largest activations and take \nv{arch/ex/old/shortcuts/share}\,\% of the estimated latency for few MACs (\emph{no operators without MACs}, R2).
Shortcuts were introduced to train very deep networks~\cite{highway,resnet}, whereas MicroHAR has only five or six convolutional blocks before the fusion and trains stably without them.
Likewise, MicroHAR uses ReLU as its only activation, because it folds into the kernels, whereas LeakyReLU, as in LITEWAY, or GELU would each add an unfused int8 operator (\emph{optimized kernels only}, R1).

\subsection{Mixing Blocks and Two Views}
\label{sec:m-mixing}
After the stems, three \emph{mixing blocks} widen the temporal context, each a full $5 \times 1$ convolution with $F$ maps, BN, and ReLU, and no shortcut.
The first has stride 2, and its output is the short view, in which each time step sees 29 input samples (0.58\,s at 50\,Hz).
The other two keep this resolution and widen it to 93 samples (1.86\,s) for the long view.
Both views share the fusion and pooling that follow, so the second view costs two blocks and a second pass but no extra parameters.

Unlike the depthwise-only blocks of LITEWAY-Light, each mixing block combines all feature maps at every time step, as CNN-HAR does.
With only $F = 8$ maps, the three blocks need \nv{arch/ex/mixing/params} parameters in total, and a full convolution has many inputs per output and thus a low cost per MAC (\emph{many inputs per output}, R4).
A depthwise-separable block would need \nv{arch/ex/block/full/paramratio}$\times$ fewer parameters, but in the ablations it costs macro-F1 on most datasets and saves less latency than its MACs suggest (\emph{parameters where they buy accuracy}, R3, \autoref{sec:abl-full}).

\begin{figure}[b]
  \centering
  \resizebox{0.82\columnwidth}{!}{%
  \begin{tikzpicture}[font=\scriptsize]
    \def\cs{0.24}\def\nf{4}\def\nc{5}
    \colorlet{m1}{blue}\colorlet{m2}{orange}\colorlet{m3}{teal}\colorlet{m4}{violet}
    \newcommand{\cell}[3]{\filldraw[draw=black!60, fill=#3] ({#1},{#2}) rectangle ++(\cs,-\cs);}
    \begin{scope}[xshift=0cm]
      \foreach \i in {1,...,\nf}{\foreach \j in {1,...,\nc}{\cell{(\i-1)*\cs}{-(\j-1)*\cs}{gray!20}}}
            \filldraw[draw=black!60, fill=gray!10] (-0.05,-1.35) -- ({\nf*\cs+0.05},-1.35) -- ({\nf*\cs/2+0.42},-1.7)
        -- ({\nf*\cs/2-0.42},-1.7) -- cycle;
      \node[font=\tiny] at ({\nf*\cs/2},-1.52) {dense};
      \foreach \i in {1,...,\nf}{\draw[black!50] ({(\i-0.5)*\cs},{-\nc*\cs}) -- ({(\i-0.5)*\cs},-1.35);}
      \foreach \k in {0,...,5}{\cell{\nf*\cs/2-3*\cs+\k*\cs}{-1.82}{gray!35}}
      \draw[black!50] ({\nf*\cs/2},-1.7) -- ({\nf*\cs/2},-1.82);
      \node[align=center] at ({\nf*\cs/2},0.62) {\textbf{Baselines}};
      \node[below, text=black!70, align=center] at ({\nf*\cs/2},{-1.9-\cs}) {$N$ outputs from all maps};
    \end{scope}
    \begin{scope}[xshift=3.0cm]
      \foreach \i in {1,...,\nf}{\foreach \j in {1,...,\nc}{\cell{(\i-1)*0.62}{-(\j-1)*\cs}{m\i!25}}}
      \foreach \i in {1,...,\nf}{
        \pgfmathsetmacro{\cx}{(\i-1)*0.62+\cs/2}
        \draw[black!50] (\cx,{-\nc*\cs}) -- (\cx,-1.35);
        \filldraw[draw=black!60, fill=m\i!12] ({\cx-0.2},-1.35) -- ({\cx+0.2},-1.35) -- ({\cx+0.13},-1.7) -- ({\cx-0.13},-1.7) -- cycle;
        \node[font=\tiny] at (\cx,-1.52) {$\mathbf{W}_{\i}$};
        \draw[black!50] (\cx,-1.7) -- (\cx,-1.82);
        \cell{\cx-\cs}{-1.82}{m\i!45}\cell{\cx}{-1.82}{m\i!45}
      }
      \pgfmathsetmacro{\md}{(\nf-1)*0.62/2+\cs/2}
      \draw[<->, black!60, >={Stealth[length=2.5pt]}] (-0.12,0) -- node[left, text=black!70] {$C$} (-0.12,{-\nc*\cs});
      \draw[<->, black!60, >={Stealth[length=2.5pt]}] (0,0.12) -- node[above, text=black!70, inner sep=1pt] {$F$ maps} ({(\nf-1)*0.62+\cs},0.12);
      \node[align=center] at (\md,0.62) {\textbf{MicroHAR}};
      \node[below, text=black!70, align=center] at (\md,{-1.9-\cs}) {$r$ outputs per map};
    \end{scope}
    \draw[<->, black!60, >={Stealth[length=2.5pt]}] (-0.12,0) -- node[left, text=black!70] {$C$} (-0.12,{-\nc*\cs});
    \draw[<->, black!60, >={Stealth[length=2.5pt]}] (0,0.12) -- node[above, text=black!70, inner sep=1pt] {$F$ maps} ({\nf*\cs},0.12);
  \end{tikzpicture}}
  \caption{Sensor fusion at one time step ($F = 4$, $C = 5$, $r = 2$).
    The baselines fuse all maps and channels in one dense layer, MicroHAR each map with its own $\mathbf{W}_m$.}
  \Description{Two schematic grids of four columns (feature maps) by five rows (sensor channels). On the left, all
    columns feed one dense block that produces six outputs, labeled Baselines. On the right, each
    column in its own color feeds its own small block W_m that produces two outputs in the same color, labeled
    MicroHAR.}
  \label{fig:fusion}
\end{figure}
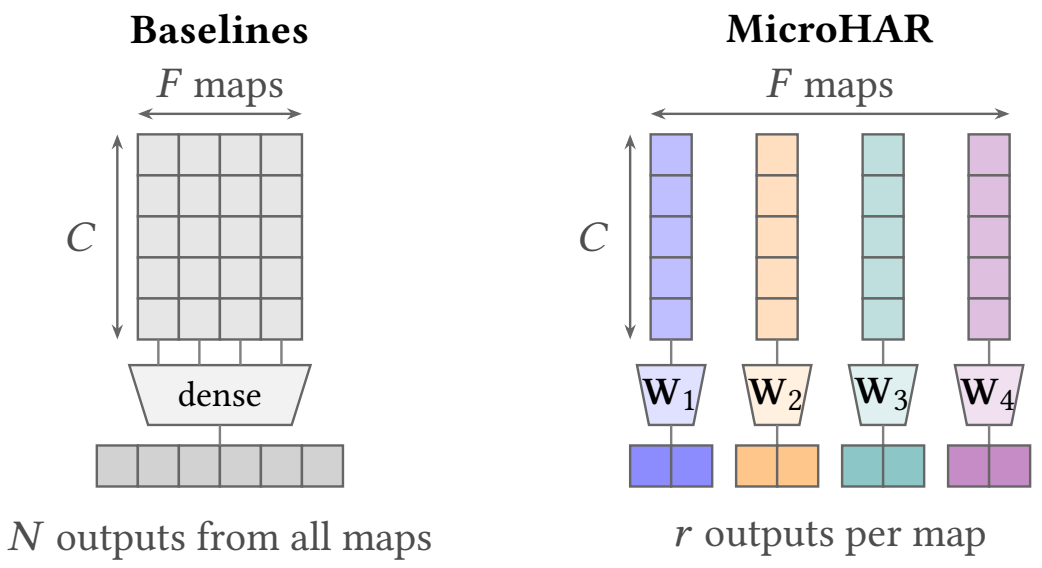

\subsection{Kernel-Aligned Sensor Fusion}
\label{sec:m-fusion}
The fusion is the only layer with weights specific to a sensor channel.
Where the baselines fuse with a dense layer that combines every feature map of every channel, MicroHAR fuses each of the $F$ maps separately (\autoref{fig:fusion}).
At every time step, it multiplies the $C$ channel values of map $m$ by its own matrix $\mathbf{W}_m \in \mathbb{R}^{r \times C}$, so that each of its $r$ outputs is a learned weighted sum of the channels.
We call $r$ the fusion width.
During training, dropout~\cite{dropout} of 0.3 acts on each view before the fusion.
The fusion is followed by a separate BN for each view, because their scales differ, and by no activation.

Fusing per map keeps the fusion small and fast.
It needs $FrC$ weights, the only ones that grow with the number of channels, against $FCN$ for a dense layer with $N$ outputs, which are \nv{arch/ex/fusion/params} in the example against \nv{arch/ex/lw/projection/params} for LITEWAY-Light's projection and \nv{arch/ex/cnn/fusion/params} for CNN-HAR's fusion (\emph{parameters where they buy accuracy}, R3).
Each output combines channels only within one map, which suffices because the encoder has already mixed the maps.
On the device, it runs as a single depthwise $1 \times C$ convolution with $r$ filters per map, which stays on the optimized path only when $r$ is a multiple of four (\emph{optimized kernels only}, R1).

\subsection{Pooling and Classification}
\label{sec:m-head}
Each of the $Fr$ fused signals of a view is reduced to its maximum over time, which records whether a pattern occurred anywhere in the window, as in CNN-HAR.
The $2Fr$ maxima of both views are concatenated, so that a linear layer with $2FrK$ weights can weigh brief events against sustained patterns directly.
The maximum over time runs as a max pooling whose window spans the whole time axis, which has an optimized kernel (\emph{optimized kernels only}, R1).
A mean over time would dilute a brief event with the rest of the window, and attention pooling, as in LITEWAY~\cite{liteway}, adds three operators that cost latency, peak RAM, and flash (\autoref{sec:abl-pooling}).

\subsection{Scaling with the Input}
\label{sec:m-scaling}
One architecture has to serve inputs from 3 to 60 channels and from 20 to 250\,Hz (\autoref{tab:datasets}).
Its encoder applies the same filters to every channel and time step, so only two hyperparameters depend on the input shape, and we derive both by fixed rules instead of tuning them per dataset.

With fixed strides, a 250\,Hz window leaves the encoder five times the time steps of a 50\,Hz window, at five times the cost of its later layers and a fifth of their span in time.

MicroHAR therefore uses three strides for windows at up to 50\,Hz and a fourth from 100\,Hz on (\emph{few output positions}, R5).
At 50 and 100\,Hz, the rates of most of our datasets, the two views thus cover the same time, about 0.6\,s and 1.9\,s, at the same number of output positions.

The fusion width $r$, the number of channel combinations per feature map, cannot exceed $C$ and must be a multiple of four to stay on the optimized path, but it need not grow with $C$, because channels are largely redundant.
MicroHAR therefore uses $r = 4$, the smallest optimized width, on \nv{arch/r/n/4} of our datasets, and $r = 2$ on the \nv{arch/r/n/2} with fewer than \nv{arch/r/few} channels, where four combinations would exceed the channels.
In the ablations, a wider fusion with $r = 8$ adds latency without a clear gain in macro-F1 (\autoref{sec:abl-fusion}).

\subsection{Mapping to the Runtime}
\label{sec:m-deploy}
MicroHAR uses four operator types (convolution, depthwise convolution, max pooling, and fully connected), all on optimized CMSIS-NN kernels, plus reshapes, padding before strided convolutions, and one concatenation.
It runs entirely in int8, without additions, transposes, or reductions.

The largest lever for latency is the memory layout, which applies \emph{few output positions} (R5) and \emph{many inputs per output} (R4) without changing what the model computes.
TFLite stores activations as NHWC, here time steps $\times$ sensor channels $\times$ feature maps.
Because a depthwise layer never combines neighboring sensor channels, the same memory can be read as time steps $\times 1 \times$ (maps $\cdot\, C$) and processed by one depthwise convolution with the filters repeated for every channel, a reshape that copies no data.
Every depthwise convolution runs in this form, from Stem~1 to the fusion, which divides their output positions by $C$ at the cost of repeating their weights in flash (\autoref{sec:abl-layout}).

Without shortcuts, each operator needs only its own input and output, and the only tensor kept for later is the short view, so the activations never exceed \nv{arch/ex/act/peak} bytes in the running example.
A complete deployment also spends time outside the kernels, which \autoref{sec:app-latency} quantifies.

\section{Experimental Setup}
\label{sec:setup}

We evaluate whether MicroHAR is as accurate as the baselines and how much it costs on the MCU.
This section describes the datasets and baselines (\autoref{sec:datasets}), the training and evaluation protocol (\autoref{sec:protocol}), and the measurements on the MCU (\autoref{sec:deployment}), with details in \autoref{sec:appendix}.

\subsection{Datasets and Baselines}
\label{sec:datasets}
\label{sec:baselines}

We evaluate on 16 datasets from the suite of HARENA~\cite{harena} (\autoref{tab:datasets} in the appendix).
Recorded with phones, watches, and body-worn sensor nodes, they cover daily activities, locomotion, sports, and falls, and span 3 to 60 sensor channels, 20 to 250\,Hz, 6 to 27 classes, and 8 to 36 subjects.

We compare MicroHAR with seven baselines that span the trade-off between macro-F1 and cost on the MCU (latency, peak RAM, and flash), all retrained under our protocol and measured on the same board.
Our main baseline is LITEWAY-Light~\cite{liteway}, among the fastest small HAR models on an MCU~\cite{harena}, and we add the full LITEWAY, which is slower but needs less RAM~\cite{harena}.
Three further small models differ in how they model time, TinyHAR~\cite{tinyhar} with attention and a recurrent layer, TinierHAR~\cite{tinierhar} with depthwise-separable convolutions and a bidirectional GRU, and MLP-HAR~\cite{mlphar} with fully connected layers.
CNN-HAR~\cite{cnnhar}, one of the most accurate architectures in HARENA, serves as the accuracy reference, although it is too large for the MCU on many datasets~\cite{harena}.
Finally, a random forest represents classical HAR, in the configuration of HARENA~\cite{harena}, 100 trees of maximum depth 8 on ten features per sensor channel (\autoref{sec:app-forest}).
Together, the baselines cover classical, convolutional, recurrent, attention-based, and fully connected models.
We leave out SPECTRA~\cite{spectra}, whose code is not released, MicroBi-ConvLSTM~\cite{microbiconvlstm}, which pairs convolutions with a bidirectional LSTM as TinierHAR does with a GRU, HPPI-Net~\cite{hppinet}, which chains several networks, and PRISM~\cite{prism}, a time-series classifier not designed for MCUs.

\subsection{Training and Evaluation Protocol}
\label{sec:protocol}
We follow HARENA~\cite{harena} in loading every dataset at its native sampling rate with the WHAR Datasets library~\cite{burzer2025whar}, in 3\,s windows with 50\,\% overlap, standardized per sensor channel with training statistics.
Subjects are assigned to $\min(10, S)$ subject-independent folds, so every subject is tested exactly once.
With at most ten subjects, this is leave-one-subject-out evaluation.
For validation, 15\,\% of each activity of the training subjects is held out in whole sessions, so that no validation window overlaps a training window.
Every neural model is trained with the same schedule, AdamW~\cite{adamw} with class-weighted cross-entropy, learning-rate halving and early stopping on the validation loss, and at most 150 epochs, with three seeds that fix folds, initialization, and batch order (\autoref{sec:app-setup}).
Our metric is pooled macro-F1~\cite{forman2010apples}, computed from the confusion matrices summed over all folds of a seed and averaged over seeds, which weights every class equally.

\subsection{Measurement on the Microcontroller}
\label{sec:deployment}
We deploy all models on a Nordic nRF5340 DK, the board and runtime that HARENA uses~\cite{harena}, whose application core is an Arm Cortex-M33 with the DSP extension at \nv{mcu/clock}\,MHz, 512\,KB of RAM, and 1\,MB of flash.
The same chip runs open wearable platforms such as the OpenEarable~2.0 earphones~\cite{openearable2}.
Models are quantized to int8 after training, with per-channel weight scales, and run with TFLM and CMSIS-NN from the nRF Connect SDK 3.0.2.
For int8 macro-F1, we quantize the model of every fold and seed, calibrate it on training windows and evaluate it on all test windows (\autoref{sec:app-ptq}).
All other macro-F1 values come from the FP32 models, which show what an architecture can learn, because some baselines were not designed for int8 and break under quantization.

We convert each model with the export and firmware of HARENA and measure its latency per window with the core's cycle counter, its peak RAM as the used tensor arena, and its flash as the firmware size (\autoref{sec:app-deploy}).
 
We also export every baseline with temporal convolutions per sensor channel in the memory layout of MicroHAR (\autoref{sec:m-deploy}) and keep this export where it lowers latency, for LITEWAY-Light, LITEWAY, TinierHAR, and TinyHAR.
The random forest runs as plain C on the same board, because TFLM cannot compute its features or walk its trees, and is quantized like the networks (\autoref{sec:app-ptq}).
Its latency includes the feature computation, and its peak RAM covers its working buffers.
We do not measure energy, because on this board it closely follows latency, as \autoref{sec:discussion} explains.

A deployment fits if it stays within the RAM and flash of the board.
To summarize a cost over datasets, we average the ratio of each model's cost to MicroHAR's as a geometric mean over the datasets where the model fits, so that the largest datasets do not dominate.
At inference, the wearable classifies the latest 3\,s of signal every 1.5\,s, a hop of half the window, as in our evaluation protocol.
Every event of up to 1.5\,s thus lies completely inside at least one window, whereas without overlap a window border could cut it, and overlapping decisions can be combined, for example by majority voting~\cite{soro2019}.
A deployment meets the real-time budget if it classifies a window within this hop.
The budget is a bound, not a target, because a model that uses all of it leaves no time for sensing, radio, or the application.

\begin{table}[b]
  \caption{All models over the \nv{n/datasets} datasets.
    F1, Int8: mean pooled macro-F1 (\%) in FP32 and int8, superscript: datasets where the int8 model runs, if not all.
    Costs: MicroHAR in ms and KB, others as geometric-mean multiple of it on the datasets where they fit.
    RT: fits and meets the \nv{board/budget/s}\,s budget.
    Bold: best neural model, and the random forest where it beats all of them.}
  \label{tab:summary}
  \footnotesize
  \setlength{\tabcolsep}{1pt}
  \begin{tabular*}{\linewidth}{@{\extracolsep{\fill}}lrrrrrrrrr@{}}
  \toprule
  & & & & & \multicolumn{3}{c}{nRF5340} & \multicolumn{2}{c}{of 16} \\
  \cmidrule(lr){6-8}\cmidrule(l){9-10}
  Model & F1 & Int8 & Params & MACs & Lat. & RAM & Flash & Fits & RT \\
  \midrule
    MicroHAR & \textbf{80.6} & \textbf{79.1} & \textbf{2.4k} & 327.6k & \textbf{67.9} & \textbf{17.6} & \textbf{153} & \textbf{16} & \textbf{16} \\
  \midrule
    LITEWAY-Light & 79.0 & 75.3 & 1.33$\times$ & \textbf{0.98}$\times$ & 2.65$\times$ & 3.26$\times$ & 1.46$\times$ & \textbf{16} & 15 \\
    LITEWAY & 76.1 & 60.9 & 1.44$\times$ & 1.15$\times$ & 6.13$\times$ & 2.61$\times$ & 1.52$\times$ & \textbf{16} & 14 \\
    TinierHAR & 80.3 & 76.2$^{15}$ & 5.82$\times$ & 2.66$\times$ & 6.26$\times$ & 12$\times$ & 3.06$\times$ & 12 & 12 \\
    MLP-HAR & 76.1 & 4.1 & 237$\times$ & 20$\times$ & 12$\times$ & 4.61$\times$ & 3.24$\times$ & 10 & 9 \\
    TinyHAR & 79.7 & 77.9$^{6}$ & 99$\times$ & 39$\times$ & 27$\times$ & 14$\times$ & 3.78$\times$ & 12 & 8 \\
    CNN-HAR & 80.0 & 78.5 & 55$\times$ & 46$\times$ & 86$\times$ & 23$\times$ & 1.72$\times$ & 8 & 1 \\
  \midrule
    Random forest & 76.4 & 75.9 & 31$\times$ & -- & \textbf{0.03}$\times$ & \textbf{0.54}$\times$ & 1.19$\times$ & 16 & 16 \\
  \bottomrule
\end{tabular*}

\end{table}

\section{Results}
\label{sec:results}

\begin{figure*}[t]
  \centering
  \includegraphics[width=\textwidth]{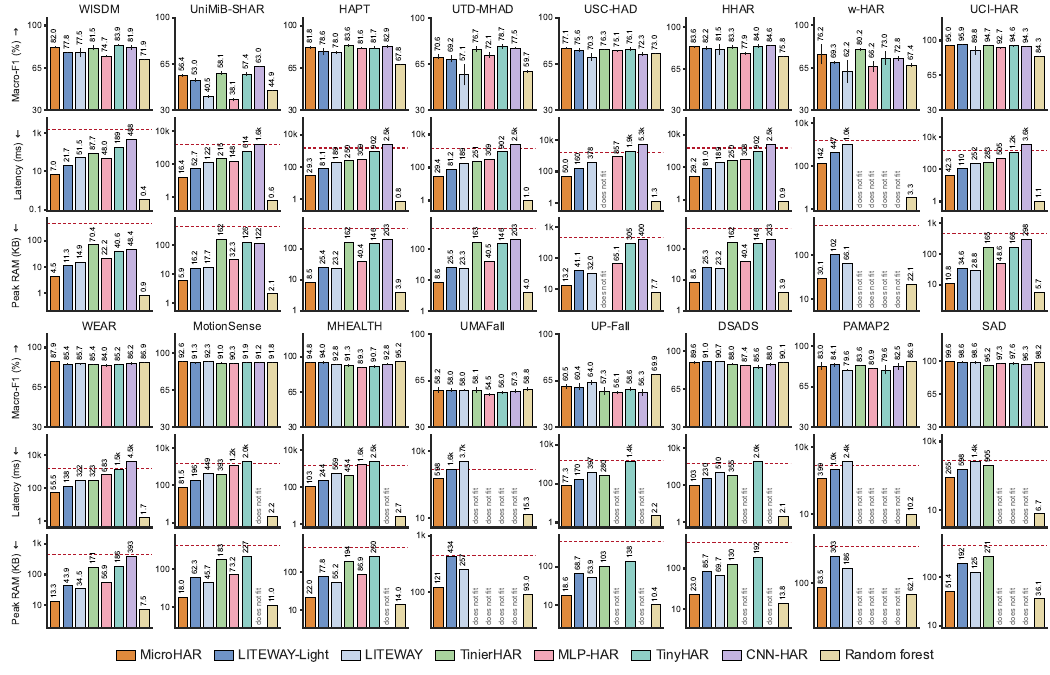}
  \caption{Macro-F1 (mean and standard deviation over three seeds, axis from 30\,\%), latency, and peak RAM (log axes) of every model per dataset, with datasets ordered by number of sensor channels.
    Dashed lines: the real-time budget of \nv{board/budget/s}\,s and the \nv{board/arena/kb}\,KB tensor arena that the firmware leaves for the model.
    Does not fit: the deployment exceeds the RAM or flash of the board.}
  \Description{Grid of bar charts, two rows of eight datasets. For each dataset, three small bar charts compare
    MicroHAR, LITEWAY-Light, LITEWAY, TinierHAR, MLP-HAR, TinyHAR, CNN-HAR, and a random forest in macro-F1, measured
    latency, and measured peak RAM, with dashed lines at the real-time budget and the available RAM.}
  \label{fig:results}
\end{figure*}

This section compares MicroHAR with the seven baselines, first in macro-F1 (\autoref{sec:res-f1}), then in cost on the MCU (\autoref{sec:res-mcu}), then in both together (\autoref{sec:pareto}), and finally by activity type (\autoref{sec:res-activity}).
\autoref{tab:summary} summarizes all models and \autoref{fig:results} shows them per dataset, and the appendix lists every dataset (\autoref{tab:ptq}) and every deployment (\autoref{tab:deployment}).

\subsection{Recognition Performance}
\label{sec:res-f1}

MicroHAR reaches a mean macro-F1 of \nv{mean/full/f1}\,\% over the \nv{n/datasets} datasets, on par with the most accurate baseline, \nv{mean/best/model}, at \nv{mean/best/f1}\,\% (\autoref{tab:summary}).
All \nv{pareto/models/n} models lie within \nv{mean/f1/range} points and thus differ far less in accuracy than in cost.
MicroHAR is \nv{vsfull/tinier/delta}, \nv{vsfull/cnn/delta}, and \nv{vsfull/tiny/delta} points ahead of the three baselines closest to it, TinierHAR, CNN-HAR, and TinyHAR, none of which fits the RAM and flash of the board on every dataset.
Against LITEWAY-Light, the fastest neural baseline, MicroHAR is \nv{vsfull/lw/delta} points ahead and better on \nv{vsfull/lw/better} of the \nv{n/datasets} datasets, so its lower cost does not come at the expense of accuracy.
LITEWAY and MLP-HAR are further behind, with MicroHAR \nv{vsfull/lwfull/delta} and \nv{vsfull/mlp/delta} points ahead.
The random forest, the only classical model and the cheapest on the board (\autoref{sec:res-mcu}), trails MicroHAR by \nv{vsfull/rf/delta} points.

A Wilcoxon signed-rank test~\cite{demsar2006} over the \nv{n/datasets} datasets, with Holm correction~\cite{holm1979} for the seven comparisons, compares MicroHAR with each baseline in macro-F1 (\autoref{tab:sig}).
At $p < 0.05$, MicroHAR is significantly more accurate than \nv{sig/yes/names}, and not significantly different from the other \nv{sig/no/n}, among them the random forest despite a gap of \nv{vsfull/rf/delta} points.

On the board, however, every model runs in int8.
Post-training quantization costs MicroHAR \nv{ptq/full/drop} points of macro-F1 (\autoref{tab:ptq}), as much as CNN-HAR (\nv{ptq/cnn/drop}) and less than LITEWAY-Light (\nv{ptq/lw/drop}), TinierHAR (\nv{ptq/tinier/drop}), and LITEWAY (\nv{ptq/lwfull/drop}), whereas the random forest loses only \nv{ptq/rf/drop}.
Some baselines break entirely. MLP-HAR collapses to \nv{ptq/mlp/int8}\,\%, because its layer normalization does not survive int8, and the int8 models of TinyHAR and TinierHAR fail on \nv{ptq/tiny/fail/n} datasets and on \nv{ptq/tinier/fail}, because a divisor quantizes to zero.
At \nv{ptq/full/int8}\,\%, MicroHAR is therefore the most accurate int8 model, \nv{ptq/full/minus/lw} points ahead of LITEWAY-Light and better on \nv{ptq/full/better/lw/n} of the \nv{n/datasets} datasets.

\begin{figure*}[t]
  \centering
  \includegraphics[width=\textwidth]{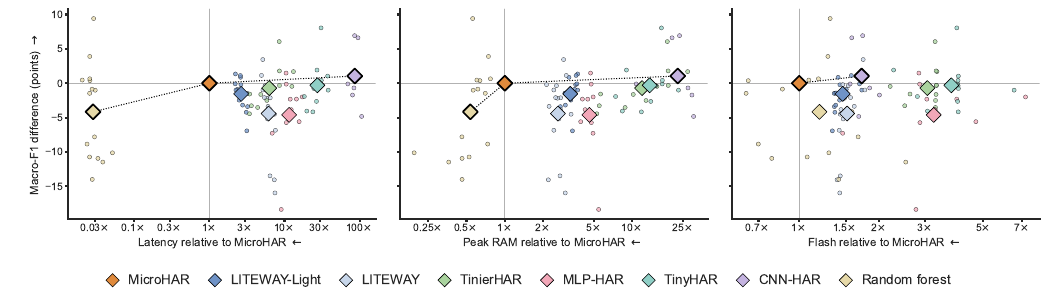}
  \caption{FP32 macro-F1 difference to MicroHAR against the cost of the int8 deployments relative to MicroHAR (int8 macro-F1: \autoref{tab:summary}).
    Small points: one per model and dataset on which it fits. Diamonds: mean per model over these datasets (geometric for the cost). Bold outline: Pareto front.}
  \Description{Three scatter plots, macro-F1 difference to MicroHAR against latency, peak RAM, and flash relative
    to MicroHAR on a log axis. LITEWAY-Light's points cluster at about three times the latency and three times the RAM,
    with macro-F1 differences between about minus seven and plus one point.}
  \label{fig:pareto}
\end{figure*}

\subsection{Cost on the Microcontroller}
\label{sec:res-mcu}
MicroHAR is the cheapest neural model on the board, although its MAC count does not show it.
LITEWAY-Light needs \nv{gmfull/lw/macs}$\times$ its MACs and \nv{gmfull/lw/params}$\times$ its parameters, yet \nv{gmfull/lw/latency}$\times$ its latency, as \autoref{sec:p-hardware} predicts.
Across all models, MACs order the neural models roughly by latency (mean Spearman correlation \nv{macrank/rho} within a dataset), but \nv{macrank/pairs/wrong/lw} of the \nv{macrank/pairs/wrong} misordered pairs (of \nv{macrank/pairs/n}) are MicroHAR and LITEWAY-Light, the pair that matters most when choosing a small model.

\paragraph{Latency}
MicroHAR takes \nv{full/ms/min} to \nv{full/ms/max}\,ms per window (\autoref{tab:deployment}) and meets the real-time budget on every dataset, while LITEWAY-Light misses it on \nv{mcu/tflm/lwfold/late}, at \nv{mcu/tflm/lwfold/uma_fall/ms}\,ms.
With windows that do not overlap, at a hop of 3\,s, LITEWAY-Light would meet the budget on every dataset as well, while MicroHAR also supports hops down to about 0.6\,s.
The memory layout of \autoref{sec:m-deploy} cuts the latency of LITEWAY-Light to \nv{fold/lw/latency}$\times$ that of its released export, at \nv{fold/lw/flash}$\times$ the flash (\autoref{tab:fold}).
If neither model uses the layout, MicroHAR is still \nv{gmfull/lw/latency/direct}$\times$ faster, so most of the gain comes from the architecture.
Beyond its faster kernels, MicroHAR avoids the operators that cost LITEWAY-Light time without MACs, and its export runs \nv{mcu/tflite/full/ops/min} to \nv{mcu/tflite/full/ops/max} operators, against \nv{mcu/tflite/lwfold/ops/min} to \nv{mcu/tflite/lwfold/ops/max} (\autoref{sec:app-latency}).

\paragraph{Memory and flash}
MicroHAR also needs the least peak RAM and flash of all neural models on every dataset, with a tensor arena of \nv{full/arena/min} to \nv{full/arena/max}\,KB and a firmware of \nv{full/flash/kb/min} to \nv{full/flash/kb/max}\,KB of the 1\,MB of flash, and \nv{gmfull/lw/ram}$\times$ lower peak RAM than LITEWAY-Light and \nv{gmfull/tinier/ram}$\times$ lower than TinierHAR.
Its activations stay small, because it has no shortcut and no activation in floating point (\emph{no operators without MACs}, R2).
LITEWAY-Light's firmware is \nv{gmfull/lw/flash}$\times$ larger, because MicroHAR needs fewer kernel types and its full convolutions share their weights across the sensor channels.

\paragraph{Other models}
Of the other neural baselines, only LITEWAY fits the RAM and flash of the board on every dataset, but it misses the budget on \nv{mcu/tflm/lwfull/late}.
TinierHAR's unrolled recurrent layer outgrows the flash or the RAM on long windows, and CNN-HAR fits on only \nv{mcu/tflm/cnn/fit/n} datasets.
The random forest fits everywhere and is faster than MicroHAR on every dataset, at \nv{mcu/rf/ms/min} to \nv{mcu/rf/ms/max}\,ms, because it computes its features in one pass and makes at most eight comparisons per tree.
But its trees take \nv{mcu/rf/model/min} to \nv{mcu/rf/model/max}\,KB, so its firmware is \nv{gmfull/rf/flash}$\times$ that of MicroHAR.

\subsection{Trade-offs Between Macro-F1 and Cost}
\label{sec:pareto}

\autoref{fig:pareto} places every model relative to MicroHAR on the same dataset and marks the Pareto front, the models that no other model beats in both cost and macro-F1.
The front consists of \nv{pareto/latency/front} for latency and of \nv{pareto/ram/front} for peak RAM, and shrinks to \nv{pareto/flash/front} for flash, because the random forest's firmware is larger.
The random forest is the only model cheaper than MicroHAR, at \nv{gmfull/rf/latency}$\times$ its latency and \nv{gmfull/rf/ram}$\times$ its peak RAM, but with a macro-F1 of \nv{mean/rf/f1} against \nv{mean/full/f1}\,\%.
LITEWAY-Light is below MicroHAR in macro-F1 on \nv{vsfull/lw/better} of the \nv{n/datasets} datasets and slower on all.
TinierHAR, TinyHAR, and CNN-HAR come close in macro-F1 only at \nv{gmfull/tinier/latency}$\times$, \nv{gmfull/tiny/latency}$\times$, and \nv{gmfull/cnn/latency}$\times$ its latency and on fewer datasets.
CNN-HAR reaches the front only because it fits on the \nv{gm/cnn/latency/n} datasets with the fewest channels, where MicroHAR differs from it by \nv{vsfull/cnn/fit/delta} points, against \nv{vsfull/cnn/delta} over all \nv{n/datasets}.

In int8, where a baseline fits and its int8 model runs (\autoref{tab:ptq}), MicroHAR's lead grows over LITEWAY-Light and TinierHAR (\nv{ptq/fit/lw/delta} and \nv{ptq/fit/tinier/delta} points, against \nv{ptq/fit/lw/float} and \nv{ptq/fit/tinier/float} in FP32), but CNN-HAR moves further ahead (\nv{ptq/fit/cnn/delta} against \nv{ptq/fit/cnn/float}) and the random forest comes closer (\nv{ptq/fit/rf/delta} against \nv{ptq/fit/rf/float}).

\subsection{Recognition by Activity Type}
\label{sec:res-activity}
A mean macro-F1 can hide differences between kinds of activities, and \autoref{sec:p-signal} expects the two views to help most on brief events.
We therefore group the classes into static postures, periodic activities (such as walking, stairs, and cycling), postural transitions (such as sit-to-stand), and falls, and compare per-class F1 within each group (\autoref{fig:activity} in the appendix), leaving out the \nv{act/leftout/n} classes that fit none (\autoref{tab:activity-groups}).

Against LITEWAY-Light, MicroHAR gains most on postural transitions (\nv{act/full/transition/mean} points per class), followed by periodic activities (\nv{act/full/periodic/mean}) and falls (\nv{act/full/fall/mean}).
MicroHAR loses only on static postures (\nv{act/full/static/mean}).
Across all models, MicroHAR is the most accurate on periodic activities (\nv{act/model/full/periodic}\,\%), the random forest on static postures (\nv{act/model/random-forest/static}\,\%), and CNN-HAR on postural transitions and falls (\nv{act/model/cnn-har/transition} and \nv{act/model/cnn-har/fall}\,\%).
Because MicroHAR and LITEWAY-Light differ in more than their views, \autoref{sec:abl-views} tests whether the gain comes from the two views.

\section{Ablation Study}
\label{sec:ablation}

\begin{table}[b]
  \caption{Ablations, three seeds each, on all \nv{n/datasets} datasets ($r = 8$: the \nv{abl/r8/n} with $C \geq 16$).
    Costs: geometric mean of the ratio to MicroHAR, on the board except MACs.
    $\Delta$F1: mean macro-F1 difference in points. W/L: datasets better or worse.
    Direct export: no memory layout.}
  \label{tab:ablation}
  \footnotesize
  \setlength{\tabcolsep}{2pt}
  \begin{tabular*}{\columnwidth}{@{\extracolsep{\fill}}lrrrrrr@{}}
  \toprule
  Variant & MACs & Lat. & RAM & Flash & $\Delta$F1 & W/L \\
  \midrule
    Short view only & 0.49 & 0.63 & 0.89 & 0.95 & $-1.7$ & 2/14 \\
    Long view only & 0.98 & 0.96 & 0.93 & 0.97 & $-0.8$ & 6/10 \\
    Separable mixing & 0.46 & 0.79 & 1.25 & 1.11 & $-1.0$ & 5/11 \\
    Attention pooling & 1.00 & 1.04 & 1.08 & 1.11 & $+0.5$ & 10/6 \\
    $r = 8$ for $C \geq 16$ & 1.05 & 1.06 & 1.02 & 1.02 & $-0.2$ & 3/4 \\
    Direct export & 1.00 & 1.29 & 0.97 & 0.99 & -- & -- \\
  \bottomrule
\end{tabular*}

\end{table}

We change one component of MicroHAR at a time, train each variant with three seeds on every dataset it applies to, and deploy it on the board (\autoref{tab:ablation}, per dataset in \autoref{tab:ablation-datasets}).
Each change to the architecture either saves cost at a loss in macro-F1 or adds cost without a clear gain, so we keep every component.
The memory layout, in contrast, saves latency at no loss.
We leave out stem shortcuts and activations other than ReLU because of their measured cost (\autoref{sec:m-stems}) and did not test what they would add in macro-F1.

\subsection{Number of Views}
\label{sec:abl-views}
MicroHAR needs both views.
With only the short view, the two unstrided mixing blocks are dropped, and with only the long view, the classifier reads the final encoder output alone.
The short view alone is the cheapest, at \nv{abl/short/ms}$\times$ the latency and \nv{abl/short/ram}$\times$ the peak RAM, but changes macro-F1 by \nv{abl/short/delta} points and is worse on \nv{abl/short/losses} of \nv{abl/short/n} datasets.
The long view alone saves little, at \nv{abl/long/ms}$\times$ the latency, and still changes macro-F1 by \nv{abl/long/delta} points, worse on \nv{abl/long/losses} datasets.

We expected the short view alone to lose on sustained patterns and the long view alone on brief events, but both lose most on falls.
Per class, removing the long view changes F1 by \nv{abl/short/transition} points on postural transitions and \nv{abl/short/fall} on falls, and removing the short view by \nv{abl/long/transition} and \nv{abl/long/fall}.
Falls thus depend on both views and postural transitions mostly on the long view, so the views do not simply divide the activities.

\subsection{Mixing Blocks}
\label{sec:abl-full}
The full mixing convolutions are the one component that buys accuracy with latency.
Replacing them with depthwise-separable blocks gives the separable variant.
It has \nv{abl/mixing/params}$\times$ the parameters and \nv{gmfull/mh/macs}$\times$ the MACs, but still \nv{abl/mixing/ms}$\times$ the latency, because depthwise filters are slow per MAC (\emph{many inputs per output}, R4).
Its memory even grows, to \nv{abl/mixing/ram}$\times$ the peak RAM and \nv{abl/mixing/flash}$\times$ the flash, because the folded depthwise filters store their weights and quantization parameters once per sensor channel, whereas a full convolution shares them.
In exchange, macro-F1 changes by \nv{abl/mixing/delta} points, worse on \nv{abl/mixing/losses} of \nv{abl/mixing/n} datasets, and int8 quantization costs it \nv{ptq/mh/drop} points against \nv{ptq/full/drop} for MicroHAR.
The full convolutions thus buy macro-F1 at a modest latency cost (\emph{parameters where they buy accuracy}, R3).
Still, the separable variant matches LITEWAY-Light in macro-F1 (\nv{mean/mh/f1} against \nv{mean/lw/f1}\,\%) with \nv{gm/lw/latency}$\times$ lower latency.

\subsection{Pooling and Fusion Width}
\label{sec:abl-pooling}
\label{sec:abl-fusion}
Neither attention pooling nor a wider fusion pays off.
Pooling the long view with attention over time, as in LITEWAY~\cite{liteway} (\autoref{sec:app-attention}), takes \nv{abl/attention/ms}$\times$ the latency, \nv{abl/attention/ram}$\times$ the peak RAM, and \nv{abl/attention/flash}$\times$ the flash.
Macro-F1 changes by \nv{abl/attention/delta} points, mostly from w-HAR~\cite{bhat2020whar} (\nv{abl/attention/delta/quiet} without it), a gain that does not justify the cost, so MicroHAR keeps the maximum.
Doubling the fusion width to $r = 8$, the next optimized width, on the \nv{abl/r8/n} datasets with at least 16 channels takes \nv{abl/r8/params}$\times$ the parameters and \nv{abl/r8/ms}$\times$ the latency and changes macro-F1 by \nv{abl/r8/delta} points (\nv{abl/r8/wins} datasets better and \nv{abl/r8/losses} worse).
The extra width buys parameters rather than accuracy, so MicroHAR keeps $r = 4$ (\emph{parameters where they buy accuracy}, R3).

\subsection{Memory Layout}
\label{sec:abl-layout}
The deployment layout of \autoref{sec:m-deploy} costs no accuracy, because it changes only how a trained model is exported.
Without it, MicroHAR takes \nv{abl/direct/ms}$\times$ the latency (\nv{abl/direct/ms/min}$\times$ to \nv{abl/direct/ms/max}$\times$, \autoref{tab:ablation}) at about the same peak RAM and flash (\nv{abl/direct/ram}$\times$ and \nv{abl/direct/flash}$\times$), because the layout divides the output positions of every depthwise convolution by $C$ (\emph{few output positions}, R5).

The ablations thus support the tested design decisions.

\section{Discussion}
\label{sec:discussion}

This section discusses the kernel-aware design, the choice of a model, and the limits of our results.

\paragraph{Kernel-aware design}
MicroHAR shows that accuracy and cost on an MCU can be designed separately.
Its accuracy builds on a simple layout inspired by CNN-HAR~\cite{cnnhar}, temporal filters shared by all sensor channels, one late fusion, and a maximum over time, which it reads at two depths.
Its low cost comes from building this layout only from layers and shapes that the MCU runs fast, choices that a MAC count mostly does not show.
Leaving out residual shortcuts saves few MACs but \nv{arch/ex/old/shortcuts/share}\,\% of the estimated latency, and processing all sensor channels in one call divides the output positions by $C$ at the same MACs.
An accurate layout therefore need not be expensive if it can be built from such layers, which holds for CNN-HAR but not necessarily for the attention and recurrent layers of TinyHAR and TinierHAR.

\paragraph{Choosing a model}
Among the neural models, MicroHAR needs no trade-off between accuracy and cost, and where latency dominates, its separable variant saves another fifth of it at about one point of macro-F1.
The random forest is faster still on every dataset, but less accurate on average (\nv{mean/rf/f1} against \nv{mean/full/f1}\,\%) and larger in flash.
It also lacks the learned features that recent approaches for adapting to a new user~\cite{kawsar2026calibration} build on, from Bayesian few-shot personalization in BayaHAR~\cite{bayahar} to test-time adaptation without labels in OFTTA~\cite{oftta}, which adapts BN statistics and class prototypes.

\paragraph{FP32 accuracy and int8 cost}
We relate FP32 macro-F1 to the cost of int8 deployments, because the two answer different questions, what an architecture can learn and what it costs on the board.
Some baselines were never designed for int8 and break under post-training quantization, and repairing them would mean changing the published architectures.
FP32 macro-F1 is the more favorable view for most baselines, as MicroHAR's lead over LITEWAY-Light grows from \nv{ptq/fit/lw/float} to \nv{ptq/fit/lw/delta} points in int8, with CNN-HAR and the random forest as exceptions (\autoref{sec:pareto}).
Quantization-aware training~\cite{jacob2018quantization} could recover part of the loss, but needs a recipe tuned to each model, and the comparison would then depend on the recipes as well as the architectures.
We therefore leave it out, and our int8 results cover only post-training quantization.

\paragraph{Latency and energy}
We infer energy from latency and do not measure it.
HARENA measured a nearly constant power on this board (median 28.2\,mW, coefficient of variation 5\,\% across models)~\cite{harena}, and MicroNets found the same on two other MCUs~\cite{micronets}, so lower latency should reduce the energy per inference almost in proportion.
This estimate covers only inference, not the power for sensing, the radio, or idle time.

\paragraph{Transfer to other microcontrollers}

All measurements come from one Cortex-M33, so the coefficients of the cost model hold for this core, but the rules R1 to R5 follow from the kernels.
Cortex-M4 and M7 cores run the same SIMD code of CMSIS-NN~\cite{cmsisnn}, so the same layers are fast there and only the coefficients need a new fit.
Other work reports the same effects on other hardware.
Depthwise convolutions are also slow for their few MACs on a RISC-V MCU, because they reuse little data~\cite{daghero2024} (R4), and removing shortcuts and activations also speeds up networks on smartphone ARM CPUs~\cite{shufflenetv2} (R2).
InstMeter~\cite{instmeter} likewise found MACs to be a poor predictor on a Cortex-M4.
We therefore expect the rules to transfer widely, but the kernels of a new target, such as a Helium core or the Arm Ethos-U microNPU~\cite{ethosu55}, have to be checked first.
A cost-model search, as in MicroNAS~\cite{micronas}, could also tune strides and widths per dataset.

\section{Conclusion}
\label{sec:conclusion}

We presented MicroHAR, a convolutional HAR architecture for MCUs that views each window at two time scales and is designed from measured kernel costs rather than MACs.
Its design rests on a cost model of the int8 CMSIS-NN kernels, which predicts the kernel latency of unseen models with a median error of \nv{mcu/val/total/mederr}\,\%, against \nv{mcu/val/mac/mederr}\,\% for MACs.
MicroHAR has the lowest latency, peak RAM, and flash of all neural models on every one of \nv{n/datasets} datasets, and the highest mean macro-F1.
In particular, it matches the most accurate baseline, \nv{mean/best/model}, with \nv{gmfull/tinier/latency}$\times$ lower latency and \nv{gmfull/tinier/ram}$\times$ lower peak RAM, and has \nv{gmfull/lw/latency}$\times$ lower latency and \nv{gmfull/lw/ram}$\times$ lower peak RAM than LITEWAY-Light at a higher macro-F1 and nearly the same MACs.
We derived MicroHAR from the kernels of CMSIS-NN, but the same method applies to any runtime whose kernels can be timed on its target.
The gains of MicroHAR show that this pays off, so kernel costs, not MACs, should guide the design of small models for MCUs.

\begin{acks}
This work was partially funded by the IPAI Foundation gGmbH (Science Residency Program) and supported by HammerHAI, an AI Factory co-funded by the EU and operated by the High-Performance Computing Center Stuttgart.
It received funding from the European High Performance Computing Joint Undertaking (EuroHPC JU) under Grant Agreement No.~101234027, co-funded by the EuroHPC JU through the EU's Digital Europe Programme, the European Commission, the German BMFTR, and the science ministries of Baden-Württemberg, Bavaria, and Lower Saxony.
Views and opinions expressed are those of the authors only and do not necessarily reflect those of the EU or the EuroHPC JU.
We used a large language model (Claude, Anthropic) to edit and proofread the text written by the authors.
\end{acks}

\bibliographystyle{ACM-Reference-Format}
\bibliography{references}

\clearpage
\appendix
\section{Measurements and Per-Dataset Results}
\label{sec:appendix}

This appendix follows the order of the paper. It details the kernel cost model (\autoref{sec:app-board}), the datasets, models, training, and quantization (\autoref{sec:app-setup}), and the deployments on the board (\autoref{sec:app-deploy}), and lists the per-dataset results behind every mean in the paper (\autoref{sec:app-results}).

\subsection{Kernel Cost Model}
\label{sec:app-board}
\begin{table}[b]
  \caption{Support of HAR layers in TFLM with CMSIS-NN on a Cortex-M33 (nRF Connect SDK 3.0.2).
    Optimized: written for the SIMD instructions of the core. Generic: CMSIS-NN kernel without them.
    Reference: no CMSIS-NN kernel, portable TFLM code. Condition: when the kernel is chosen.
    \autoref{tab:kernels} gives the costs.}
  \label{tab:operators}
  \footnotesize
  \setlength{\tabcolsep}{3pt}
  \begin{tabular*}{\linewidth}{@{\extracolsep{\fill}}lll@{}}
    \toprule
    Layer & Kernel & Condition \\
    \midrule
    \multicolumn{3}{@{}l}{\emph{Free: folded into the previous kernel}} \\
    BatchNorm                     & previous kernel                       & after conv., linear \\
    ReLU, ReLU6                   & output clamp                          & after conv., linear \\
    \midrule
    \multicolumn{3}{@{}l}{\emph{Optimized CMSIS-NN kernel}} \\
    Convolution $k \times 1$      & \texttt{convolve\_s8}                 & -- \\
    Convolution $1 \times 1$      & \texttt{convolve\_1x1\_s8\_fast}      & stride 1, no padding \\
                                  & \texttt{convolve\_1x1\_s8}            & strided \\
    Depthwise $k \times 1$        & \texttt{depthwise\_conv\_s8\_opt}     & multiplier 1 \\
                                  & \texttt{depthwise\_conv\_s8}, 4-wide  & multiplier $4n$ \\
    Linear                        & \texttt{fully\_connected\_s8}         & -- \\
    Residual addition             & \texttt{elementwise\_add\_s8}         & -- \\
    Elementwise product           & \texttt{elementwise\_mul\_s8}         & -- \\
    Max pooling                   & \texttt{max\_pool\_s8}                & -- \\
    Average pooling               & \texttt{avgpool\_s8}                  & -- \\
    Softmax                       & \texttt{softmax\_s8}                  & -- \\
    \midrule
    \multicolumn{3}{@{}l}{\emph{Generic CMSIS-NN kernel}} \\
    Depthwise $k \times 1$        & \texttt{depthwise\_conv\_s8}, scalar  & other multipliers \\
    \midrule
    \multicolumn{3}{@{}l}{\emph{Reference: no CMSIS-NN kernel}} \\
    LeakyReLU                     & separate pass                         & -- \\
    ELU, GELU                     & lookup table                          & -- \\
    Max over an axis              & \texttt{REDUCE\_MAX}                  & -- \\
    Permutation                   & \texttt{TRANSPOSE}                    & -- \\
    \bottomrule
  \end{tabular*}
\end{table}

\begin{table*}[t]
  \caption{Cost of CMSIS-NN kernels and TFLM reference operators on the nRF5340 (Cortex-M33, \nv{mcu/clock}\,MHz,
    int8). Fitted cycles: coefficients of \autoref{eq:latency}, fitted with \autoref{eq:fit} on the kernel grid: $f$ per call, $a$ per output position, $b$ per MAC, and $c$ per output element. Measured cycles / MAC: median over
    the grid. $n$: grid operators per kernel.}
  \label{tab:kernels}
  \footnotesize
  \begin{tabular*}{\textwidth}{@{\extracolsep{\fill}}llrrrrrr@{}}
  \toprule
  & & & \multicolumn{4}{c}{Fitted cycles} & Measured \\
  \cmidrule(lr){4-7}
  Operator & Kernel & $n$ & $f$, per call & $a$, per position & $b$, per MAC & $c$, per element & cycles / MAC \\
  \midrule
    Convolution, $k > 1$ & \texttt{arm\_convolve\_s8} & 376 & 4{,}307 & 934 & 2.4 & 57 & 5.7 \\
    Convolution $1{\times}1$, stride 1 & \texttt{arm\_convolve\_1x1\_s8\_fast} & 114 & 997 & 41 & 1.8 & 53 & 9.2 \\
    Convolution $1{\times}1$, stride 2 & \texttt{arm\_convolve\_1x1\_s8} & 114 & 7{,}507 & 12 & 2.8 & 70 & 12.1 \\
    Depthwise, multiplier 1 & \texttt{arm\_depthwise\_conv\_s8\_opt} & 166 & 5{,}274 & 418 & 18.3 & 32 & 40.9 \\
    Depthwise, multiplier $4n$, $k{\times}1$ & \texttt{arm\_depthwise\_conv\_s8} & 103 & 0 & 229 & 10.5 & 98 & 33.1 \\
    Depthwise, multiplier $4n$, other & \texttt{arm\_depthwise\_conv\_s8} & 24 & 0 & 359 & 3.8 & 82 & 9.9 \\
    Depthwise, other multiplier & \texttt{arm\_depthwise\_conv\_s8} & 39 & 0 & 426 & 18.8 & 209 & 41.7 \\
    Fully connected & \texttt{arm\_fully\_connected\_s8} & 85 & 592 & -- & 2.3 & 78 & 4.4 \\
    Elementwise add & \texttt{arm\_elementwise\_add\_s8} & 3 & 385 & -- & -- & 127 & -- \\
    Elementwise multiply & \texttt{arm\_elementwise\_mul\_s8} & 3 & 307 & -- & -- & 54 & -- \\
    Max pooling & \texttt{arm\_max\_pool\_s8} & 16 & 1{,}317 & -- & -- & 8 & -- \\
    Average pooling & \texttt{arm\_avgpool\_s8} & 16 & 1{,}156 & -- & -- & 8 & -- \\
    Softmax & \texttt{arm\_softmax\_s8} & 4 & 449 & -- & -- & 694 & -- \\
    Reduce max & reference & 16 & 528 & -- & -- & 113 & -- \\
    Transpose & reference & 3 & 199 & -- & -- & 6 & -- \\
    LeakyReLU & reference & 3 & 187 & -- & -- & 20 & -- \\
    ELU, GELU (lookup table) & reference & 3 & 120 & -- & -- & 9 & -- \\
  \bottomrule
\end{tabular*}

\end{table*}

\paragraph{Kernel measurements}
We time single operators rather than whole models, so that each cost can be attributed to a kernel and a shape.
A bare-metal firmware calls each CMSIS-NN kernel with the operator's shape and random int8 data, and times operators without a CMSIS-NN kernel with code that follows the TFLM reference implementation.
With weights and activations in RAM and interrupts disabled, the cycle counter times each call, and after two warm-up runs we take the median of \nv{mcu/runs} runs, which differs from the minimum by a negligible number of cycles.
The grid of \nv{mcu/grid/n} operators varies, for every convolution and depthwise kernel, the maps from 1 to 416, the temporal kernel size from 1 to 7, the stride from 1 to 2, and the sensor channels from 1 to 52.
It further covers depthwise multipliers from 2 to 8, elementwise operators on 256 to 16,384 values, and pooling over 8 to 76 time steps, for which $E$ in \autoref{eq:latency} counts the elements read.
For each kernel, we fit the coefficients $\theta = (f, a, b, c)$ of \autoref{eq:latency} to its $n$ measured operators $i$, with features $x_i = (1, P_i, M_i, E_i)$ and measured cycles $y_i$, as
\begin{equation}
  \hat{\theta} = \operatorname*{arg\,min}_{\theta \geq 0} \sum_{i=1}^{n} \left( \frac{x_i^{\top} \theta - y_i}{y_i} \right)^{2},
  \label{eq:fit}
\end{equation}
that is, least squares on the relative error, so that fast and slow operators count equally, with every coefficient non-negative, because each is a cost, solved as non-negative least squares~\cite{lawson1974nnls}.
These measurements leave out the per-operator overhead of the TFLM interpreter and the wait states of reading weights from flash.
At run time, TFLM chooses each operator's kernel from its type and shape by the dispatch rules of CMSIS-NN, which we read from its source (\autoref{tab:operators}).

\paragraph{Validation of the cost model}
\label{sec:app-validation}
\begin{table}[t]
  \caption{Error of the latency predicted by the cost model for whole models, against the sum of their operators measured on the board. MAC count: absolute error of a latency proportional to MACs, at the one rate in cycles per MAC that fits these models best.}
  \label{tab:validation}
  \footnotesize
  \begin{tabular*}{\linewidth}{@{\extracolsep{\fill}}lrr@{}}
    \toprule
    Model & Datasets & Error (\%) \\
    \midrule
    MicroHAR & \nv{mcu/val/full/n} & \nv{mcu/val/full/err/lo} to \nv{mcu/val/full/err/hi} \\
    LITEWAY-Light, deployment layout & \nv{mcu/val/lwfold/n} & \nv{mcu/val/lwfold/err/lo} to \nv{mcu/val/lwfold/err/hi} \\
    LITEWAY-Light, as released & \nv{mcu/val/lw/n} & \nv{mcu/val/lw/err/lo} to \nv{mcu/val/lw/err/hi} \\
    CNN-HAR & \nv{mcu/val/cnn/n} & \nv{mcu/val/cnn/err/lo} to \nv{mcu/val/cnn/err/hi} \\
    \midrule
    MAC count, all above & \nv{mcu/val/models/n} & median \nv{mcu/val/mac/mederr}, max \nv{mcu/val/mac/maxerr} \\
    \bottomrule
  \end{tabular*}
\end{table}

We test the fitted model on whole models it never saw, each given as the operators its TFLite export would contain: MicroHAR, LITEWAY-Light in the deployment layout of \autoref{sec:m-deploy} and as released, and CNN-HAR, on every dataset where all their operators fit the buffers of our benchmark, \nv{mcu/heldout/n} operators in total (\autoref{tab:validation}).
A single operator is predicted with a median error of \nv{mcu/val/op/mederr}\,\%.
Only LITEWAY-Light as released is underestimated by more than 10\,\%, whereas its deployment layout, which our estimates use, is predicted as well as MicroHAR.
The deployments on the board also run LITEWAY-Light in this layout (\autoref{sec:app-fold}).
Stem~1, a depthwise convolution with multiplier 4 and a kernel along time, gets its own coefficients (\autoref{tab:kernels}), fitted on \nv{mcu/k/dwmult4ktime/n} layers of this shape, because its kernel loops over kernel rows outside and columns inside, so every tap along time pays the outer-loop overhead.
Even so, the model predicts Stem~1 \nv{mcu/mh/stem1/err}\,\% too low and the full convolutions of MicroHAR slightly too low.
The operator lists match the int8 TFLite exports of MicroHAR in every operator type and MAC on all \nv{n/datasets} datasets, apart from the quantization, reshape, padding, and concatenation operators of the export itself.
The exports of LITEWAY-Light and CNN-HAR have the same MACs as their lists, but the converter decomposes the ELU of LITEWAY-Light and the local response normalization of CNN-HAR into several elementwise operators and adds transposes, so their deployments run more operators than the cost model sees.

\subsection{Datasets, Models, and Training}
\label{sec:app-setup}
\begin{table}[t]
  \caption{Datasets, ordered by number of sensor channels, with 3\,s windows at 50\,\% overlap.
    Subj.: subjects, Ch.: sensor channels, Cls.: classes, $T$: steps per window.}
  \label{tab:datasets}
  \footnotesize
  \setlength{\tabcolsep}{4pt}
  \begin{tabular*}{\linewidth}{@{\extracolsep{\fill}}lrrrrrr@{}}
    \toprule
    Dataset & Subj. & Ch. & Cls. & Hz & $T$ & Windows \\
    \midrule
    WISDM~\cite{kwapisz2011wisdm}                & 36 &  3 &  6 &  20 &  60 & 33\,724 \\
    UniMiB-SHAR~\cite{micucci2017unimib}         & 30 &  3 & 17 &  50 & 150 &  7\,207 \\
    HAPT~\cite{reyesortiz2016hapt}               & 30 &  6 & 12 &  50 & 150 &  9\,070 \\
    UTD-MHAD~\cite{chen2015utdmhad}              &  8 &  6 & 27 &  50 & 150 &     796 \\
    USC-HAD~\cite{zhang2012uschad}               & 14 &  6 & 12 & 100 & 300 & 17\,604 \\
    HHAR~\cite{stisen2015hhar}                   &  9 &  6 &  6 &  50 & 150 & 45\,654 \\
    w-HAR~\cite{bhat2020whar}                    & 22 &  7 &  8 & 250 & 750 &  4\,919 \\
    UCI-HAR~\cite{anguita2013public}             & 30 &  9 &  6 &  50 & 150 &  8\,188 \\
    WEAR~\cite{bock2024wear}                     & 24 & 12 & 18 &  50 & 150 & 26\,748 \\
    MotionSense~\cite{malekzadeh2019motionsense} & 24 & 18 &  6 &  50 & 150 & 18\,307 \\
    MHEALTH~\cite{banos2014mhealthdroid}         & 10 & 23 & 12 &  50 & 150 &  4\,348 \\
    UMAFall~\cite{casilari2017umafall}           & 19 & 39 & 15 & 200 & 600 &  6\,240 \\
    UP-Fall~\cite{martinez2019upfall}            & 17 & 42 & 11 &  20 &  60 &  9\,006 \\
    DSADS~\cite{altun2010dsads}                  &  8 & 45 & 19 &  25 &  75 & 18\,240 \\
    PAMAP2~\cite{reiss2012pamap2}                &  9 & 52 & 12 & 100 & 300 & 12\,786 \\
    SAD~\cite{shoaib2014sad}                     & 10 & 60 &  7 &  50 & 150 &  8\,330 \\
    \bottomrule
  \end{tabular*}
\end{table}

\paragraph{Training}
Beyond \autoref{sec:protocol}, training uses the following details.
Data are loaded with the WHAR Datasets library\footnote{{\url{https://github.com/teco-kit/whar-datasets}}}, and each window takes the label of its session.
Subjects are shuffled with the run's seed and assigned round-robin to the folds.
For validation, sessions of each activity are moved whole, in random order, until 15\,\% of its windows are reached, the last session is cut so that the share is exact, and training windows that overlap its validation windows are discarded.
AdamW uses a learning rate of $10^{-3}$, a weight decay of $10^{-4}$, and batches of 64, skipping the incomplete batch at the end of an epoch, so that a few windows neither take a full optimizer step nor distort the BN statistics.
The cross-entropy is weighted by inverse class frequency in the fold's training windows, normalized to a mean weight of one.
The neural baselines keep the architecture-internal hyperparameters of their original implementations, as in HARENA~\cite{harena}, and are trained with the same schedule as MicroHAR.
An epoch improves if it lowers the best class-weighted validation loss by at least 0.1\,\%. After every 5 epochs without improvement, the learning rate is halved, after 15 training stops, and the weights with the lowest validation loss are restored.
The seeds are 0, 1, and 2, and each also fixes the validation split, so all models see the same data for a given seed.
Pooled macro-F1 averages over the classes present in the test data.

\paragraph{Random forest}
\label{sec:app-forest}
The random forest~\cite{breiman2001rf} uses the configuration of HARENA~\cite{harena}, implemented with scikit-learn~\cite{scikitlearn}.
From every sensor channel of a window, it computes the ten minimal features of tsfresh~\cite{tsfresh}, the sum, median, mean, length, standard deviation, variance, root mean square, maximum, absolute maximum, and minimum, with the population standard deviation and variance.
The length is constant for a fixed window and is kept only to match this feature set.
A scikit-learn random forest with 100 trees, a maximum depth of 8, at least 10 windows per leaf, and the library's defaults otherwise is fitted on all training windows of the fold, seeded with the run's seed.
It needs no validation windows, because it has no early stopping, and its classes are not weighted.

\paragraph{Attention variant}
\label{sec:app-attention}
The attention variant of \autoref{sec:abl-pooling} keeps the maximum on the short view.
On the fused long view, a $1 \times 1$ convolution scores each time step, a softmax over time turns these scores into weights that sum to one, and each fused map is pooled as the weighted sum of its time steps, with the same weights for all maps.
Sharp weights reproduce a maximum and flat weights a mean, so the pooling can learn anything between the two.
Its macro-F1 differs by less than the spread across seeds (\nv{mean/full/sd} points for MicroHAR), and at most half a point per class in every activity group, from \nv{abl/attention/fall} on falls to \nv{abl/attention/periodic} on periodic activities.

\paragraph{Int8 post-training quantization}
\label{sec:app-ptq}
For \autoref{tab:ptq}, the trained model of every fold and seed is quantized as for the deployments (\autoref{sec:app-deploy}), by static post-training quantization with litert-torch~\cite{literttorch}, per-channel weight scales, and the input and output in floating point.
It is calibrated on \nv{ptq/calibration} training windows of its fold and evaluated on all test windows of the fold with the integer kernels of the LiteRT interpreter, whose arithmetic TFLM and CMSIS-NN follow.
Before quantization, the converted model predicts as the PyTorch model on the first \nv{ptq/check} test windows of every fold, so the change in macro-F1 comes from quantization alone.
The random forest rounds its input the same way, to int8 with one scale for the whole window.
It computes its ten features per channel from the int8 window in integer arithmetic and requantizes them to int8 with one scale per feature, because the features differ by orders of magnitude, like the output channels of a layer.
Its split thresholds are stored in int8 in the scale of their feature and its leaf probabilities in 8 bits, and the firmware of \autoref{sec:deployment} reproduces the features and classes of this reference on all test windows of the measured folds.

\begin{table*}[b]
  \caption{Ablations per dataset, three seeds each, as in \autoref{tab:ablation}.
    F1: pooled macro-F1 (\%) of MicroHAR.
    $\Delta$F1: change in points.
    Lat., RAM, Flash: ratio of latency, peak RAM, and flash to the reference in complete deployments on the board.
    The reference is MicroHAR, and $r = 8$ applies only to the datasets with $C \geq 16$.
    Direct export: the same trained MicroHAR without the memory layout, so macro-F1 is unchanged.}
  \label{tab:ablation-datasets}
  \scriptsize
  \setlength{\tabcolsep}{1pt}
  \begin{tabular*}{\textwidth}{@{\extracolsep{\fill}}lrrrrrrrrrrrrrrrrrrrrrrrr@{}}
  \toprule
  & & \multicolumn{4}{c}{Short view only} & \multicolumn{4}{c}{Long view only} & \multicolumn{4}{c}{Separable mixing} & \multicolumn{4}{c}{Attention pooling} & \multicolumn{4}{c}{$r = 8$} & \multicolumn{3}{c}{Direct export} \\
  \cmidrule(lr){3-6}\cmidrule(lr){7-10}\cmidrule(lr){11-14}\cmidrule(lr){15-18}\cmidrule(lr){19-22}\cmidrule(lr){23-25}
  Dataset & F1 & $\Delta$F1 & Lat. & RAM & Flash & $\Delta$F1 & Lat. & RAM & Flash & $\Delta$F1 & Lat. & RAM & Flash & $\Delta$F1 & Lat. & RAM & Flash & $\Delta$F1 & Lat. & RAM & Flash & Lat. & RAM & Flash \\
  \midrule
  WISDM & 82.0 & $-2.1$ & 0.59 & 0.72 & 0.95 & $-0.5$ & 0.90 & 0.82 & 0.96 & $-3.1$ & 0.86 & 1.35 & 1.03 & $-0.6$ & 1.06 & 1.14 & 1.12 & -- & -- & -- & -- & 1.39 & 0.98 & 1.02 \\
  UniMiB-SHAR & 56.4 & $-7.8$ & 0.59 & 0.79 & 0.95 & $-2.6$ & 0.91 & 0.87 & 0.96 & $-2.4$ & 0.84 & 1.26 & 1.03 & $+0.9$ & 1.05 & 1.14 & 1.12 & -- & -- & -- & -- & 1.39 & 1.00 & 1.02 \\
  HAPT & 81.8 & $-0.4$ & 0.59 & 0.84 & 0.95 & $+0.3$ & 0.94 & 0.89 & 0.96 & $-1.1$ & 0.80 & 1.25 & 1.05 & $+0.5$ & 1.04 & 1.13 & 1.12 & -- & -- & -- & -- & 1.45 & 0.99 & 1.01 \\
  UTD-MHAD & 70.6 & $-2.1$ & 0.59 & 0.84 & 0.95 & $-4.4$ & 0.94 & 0.89 & 0.96 & $-0.3$ & 0.80 & 1.25 & 1.05 & $+3.6$ & 1.04 & 1.13 & 1.12 & -- & -- & -- & -- & 1.45 & 0.99 & 1.01 \\
  USC-HAD & 77.1 & $-2.4$ & 0.76 & 0.90 & 0.95 & $+0.9$ & 0.96 & 0.93 & 0.96 & $+0.5$ & 0.81 & 1.22 & 1.06 & $+1.0$ & 1.04 & 1.09 & 1.11 & -- & -- & -- & -- & 1.31 & 0.98 & 1.01 \\
  HHAR & 83.6 & $-3.4$ & 0.59 & 0.84 & 0.95 & $-0.1$ & 0.94 & 0.89 & 0.96 & $-1.9$ & 0.80 & 1.25 & 1.05 & $+0.3$ & 1.04 & 1.13 & 1.12 & -- & -- & -- & -- & 1.45 & 0.99 & 1.01 \\
  w-HAR & 76.2 & $-1.3$ & 0.77 & 0.95 & 0.95 & $-1.4$ & 0.99 & 0.97 & 0.97 & $+0.4$ & 0.80 & 1.10 & 1.06 & $+5.1$ & 1.03 & 1.07 & 1.10 & -- & -- & -- & -- & 1.30 & 1.00 & 1.01 \\
  UCI-HAR & 95.0 & $-1.2$ & 0.59 & 0.87 & 0.95 & $-0.5$ & 0.97 & 0.91 & 0.96 & $-0.7$ & 0.79 & 1.25 & 1.06 & $+0.7$ & 1.04 & 1.10 & 1.12 & -- & -- & -- & -- & 1.36 & 0.99 & 1.01 \\
  WEAR & 87.9 & $-2.2$ & 0.59 & 0.90 & 0.95 & $+0.2$ & 0.95 & 0.93 & 0.96 & $-1.1$ & 0.78 & 1.24 & 1.08 & $-0.4$ & 1.04 & 1.08 & 1.11 & -- & -- & -- & -- & 1.30 & 0.99 & 1.00 \\
  MotionSense & 92.6 & $-0.3$ & 0.59 & 0.92 & 0.95 & $+0.3$ & 0.98 & 0.95 & 0.96 & $-0.9$ & 0.77 & 1.24 & 1.11 & $+0.4$ & 1.03 & 1.06 & 1.11 & $+0.7$ & 1.08 & 1.03 & 1.02 & 1.24 & 0.98 & 0.99 \\
  MHEALTH & 94.8 & $-0.8$ & 0.59 & 0.94 & 0.95 & $-0.7$ & 0.98 & 0.96 & 0.96 & $-3.2$ & 0.77 & 1.24 & 1.13 & $-1.9$ & 1.03 & 1.05 & 1.11 & $-1.3$ & 1.07 & 1.02 & 1.02 & 1.22 & 0.98 & 0.98 \\
  UMAFall & 58.2 & $+0.1$ & 0.77 & 0.99 & 0.97 & $+0.1$ & 1.00 & 0.99 & 0.98 & $+1.0$ & 0.77 & 1.09 & 1.18 & $-2.4$ & 1.03 & 1.01 & 1.07 & $-0.8$ & 1.04 & 1.00 & 1.02 & 1.17 & 0.99 & 0.97 \\
  UP-Fall & 60.5 & $+2.7$ & 0.58 & 0.93 & 0.95 & $+0.2$ & 0.98 & 0.95 & 0.97 & $+1.3$ & 0.76 & 1.48 & 1.22 & $-0.5$ & 1.03 & 1.04 & 1.10 & $+0.4$ & 1.07 & 1.03 & 1.02 & 1.17 & 0.86 & 0.95 \\
  DSADS & 89.6 & $-1.7$ & 0.58 & 0.94 & 0.95 & $-0.3$ & 0.98 & 0.96 & 0.96 & $+0.3$ & 0.76 & 1.41 & 1.23 & $+1.0$ & 1.03 & 1.04 & 1.10 & $+0.6$ & 1.07 & 1.02 & 1.03 & 1.17 & 0.88 & 0.95 \\
  PAMAP2 & 83.0 & $-1.0$ & 0.77 & 0.98 & 0.97 & $-3.7$ & 1.00 & 0.99 & 0.97 & $-2.9$ & 0.77 & 1.17 & 1.27 & $-0.5$ & 1.03 & 1.01 & 1.08 & $-0.4$ & 1.04 & 1.01 & 1.02 & 1.16 & 0.96 & 0.95 \\
  SAD & 99.6 & $-3.1$ & 0.59 & 0.97 & 0.96 & $-0.9$ & 0.99 & 0.98 & 0.97 & $-1.9$ & 0.76 & 1.24 & 1.26 & $+0.2$ & 1.03 & 1.02 & 1.09 & $-0.5$ & 1.07 & 1.01 & 1.02 & 1.16 & 0.98 & 0.93 \\
  \bottomrule
\end{tabular*}

\end{table*}

\subsection{Deployment on the Board}
\label{sec:app-deploy}
\paragraph{Complete deployments}
\label{sec:app-latency}
Unlike the kernel measurements, complete deployments include the interpreter.
We build them with the export and firmware of HARENA~\cite{harena}, litert-torch and TFLM compiled for size, so that our numbers are comparable to theirs.
On HAPT, LITEWAY-Light as released takes \nv{mcu/tflm/lw/hapt/ms}\,ms, against the 94\,ms that HARENA measured~\cite{harena}.
Because latency and memory do not depend on the weights, these deployments use untrained models.
The interpreter adds more to LITEWAY-Light as released, whose deployment takes \nv{mcu/tflm/lw/over/min} to \nv{mcu/tflm/lw/over/max} times the time of its kernels alone, against \nv{mcu/tflm/mh/over/min} to \nv{mcu/tflm/mh/over/max} times for the separable variant of MicroHAR, because it runs more operators, several without a CMSIS-NN kernel.

\paragraph{Changes at export}
As in HARENA, local response normalization in CNN-HAR is rewritten into equivalent slices and additions, the FFT in MLP-HAR into a multiplication with the matrix of the discrete Fourier transform, and the recurrent layers of TinierHAR and TinyHAR are unrolled over time.
For MicroHAR, the converter wraps each change between the views of \autoref{sec:m-deploy} in transposes, which we merge into one reshape with bit-identical outputs.

\paragraph{Baselines in the folded layout}
\label{sec:app-fold}
We also export the baselines in the layout of \autoref{sec:m-deploy}, without retraining, by replacing each convolution over time that acts on every map alone with the equivalent depthwise convolution on the folded view, with its BatchNorm absorbed, after checking that the outputs stay the same.
This lowers the latency of LITEWAY-Light, LITEWAY, TinierHAR, and TinyHAR, at a slightly higher peak RAM and flash, so we deploy them in this layout (\autoref{tab:fold}).
CNN-HAR becomes slower and MLP-HAR has no such convolution, so both run as released.

\begin{table}[t]
  \caption{Baselines exported in the folded layout. Conv.: folded convolutions. Folded / released: each baseline relative to its own released export, not to MicroHAR, as a geometric mean over the datasets where both fit. Fits: datasets, the same for both exports.}
  \label{tab:fold}
  \small
  \begin{tabular*}{\columnwidth}{@{\extracolsep{\fill}}lrrrrrl@{}}
\toprule
 & & \multicolumn{3}{c}{Folded / released} & & \\
\cmidrule(lr){3-5}
Model & Conv. & Lat. & RAM & Flash & Fits & Deployed \\
\midrule
LITEWAY-Light & 8 & 0.84 & 1.11 & 1.13 & 16 & folded \\
LITEWAY & 8 & 0.93 & 1.22 & 1.16 & 16 & folded \\
TinierHAR & 8 & 0.87 & 1.05 & 1.07 & 12 & folded \\
TinyHAR & 1 & 1.00 & 1.02 & 1.03 & 12 & folded \\
CNN-HAR & 1 & 1.03 & 1.01 & 1.04 & 8 & released \\
MLP-HAR & 0 & \multicolumn{3}{c}{no such layer} & & released \\
\bottomrule
\end{tabular*}

\end{table}

\paragraph{Contents of the arena}
\label{sec:deploy-memory}
We read which tensors are live at the peak from the lifetimes that TFLM plans for the exported model.
Besides the activations of the architecture, the export adds two costs: the firmware passes the window in floating point, so the first operator holds it next to its int8 copy, five bytes per input value, and the converter places a padding operator, which copies its input, before each strided convolution.
The rest of the arena holds the interpreter's description of every tensor and operator, the per-channel requantization parameters, and the scratch buffers of the kernels, and grows with the number of operators, to \nv{mcu/mem/lw/over/min} to \nv{mcu/mem/lw/over/max}\,KB for LITEWAY-Light.
For TinierHAR, whose recurrent layer unrolls into \nv{mcu/mem/tinier/ops/min} to \nv{mcu/mem/tinier/ops/max} operators, these structures take \nv{mcu/mem/tinier/over/min} to \nv{mcu/mem/tinier/over/max}\,KB, while its activations take at most \nv{mcu/mem/tinier/share/max}\,\% of the arena.

\subsection{Per-Dataset Results}
\label{sec:app-results}
\begin{figure}[t]
  \centering
  \includegraphics[width=\columnwidth]{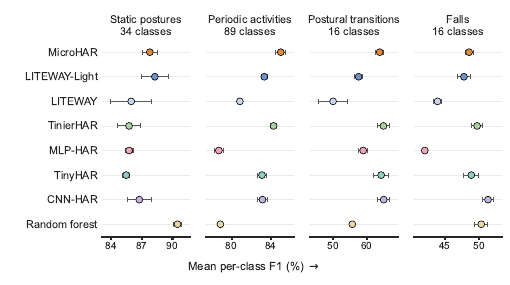}
  \caption{Mean per-class F1 by activity type over the classes of all datasets (mean and standard deviation over three seeds).
    Each panel has its own scale.}
  \Description{Strip plot of per-class F1 differences in four rows. Static postures scatter around a mean of about
    minus half a point, periodic activities around plus two, postural transitions around plus six points with several
    classes above plus ten, and falls around plus one.}
  \label{fig:activity}
\end{figure}

The means in the paper summarize four per-dataset tables: macro-F1 of every model in FP32 and after int8 quantization (\autoref{tab:ptq}), every complete deployment (\autoref{tab:deployment}), the macro-F1 and cost of every ablation (\autoref{tab:ablation-datasets}), and the classes of each activity group in \autoref{sec:res-activity} (\autoref{tab:activity-groups}).
\autoref{fig:activity} shows the per-class F1 of every model by activity group.

\paragraph{Significance}
\label{sec:app-sig}
For each baseline, a Wilcoxon signed-rank test~\cite{demsar2006} compares MicroHAR with the baseline in mean FP32 macro-F1 over the \nv{n/datasets} datasets, and the Holm method~\cite{holm1979} corrects the seven $p$-values (\autoref{tab:sig}).

\begin{table}[t]
  \caption{MicroHAR against each baseline over the \nv{n/datasets} datasets in FP32 macro-F1.
    $\Delta$F1: mean difference in points. Better: datasets where MicroHAR is more accurate.
    $p$: Wilcoxon signed-rank test, Holm-corrected. Bold: significant at $p < 0.05$.}
  \label{tab:sig}
  \footnotesize
  \begin{tabular*}{\linewidth}{@{\extracolsep{\fill}}lrrr@{}}
    \toprule
    Baseline & $\Delta$F1 & Better & $p$ \\
    \midrule
    LITEWAY-Light  & \nv{vsfull/lw/delta}     & \nv{vsfull/lw/better}     & \textbf{\nv{sig/lw/p}} \\
    LITEWAY        & \nv{vsfull/lwfull/delta} & \nv{vsfull/lwfull/better} & \textbf{\nv{sig/lwfull/p}} \\
    TinierHAR      & \nv{vsfull/tinier/delta} & \nv{vsfull/tinier/better} & \nv{sig/tinier/p} \\
    TinyHAR        & \nv{vsfull/tiny/delta}   & \nv{vsfull/tiny/better}   & \nv{sig/tiny/p} \\
    MLP-HAR        & \nv{vsfull/mlp/delta}    & \nv{vsfull/mlp/better}    & \textbf{\nv{sig/mlp/p}} \\
    CNN-HAR        & \nv{vsfull/cnn/delta}    & \nv{vsfull/cnn/better}    & \nv{sig/cnn/p} \\
    Random forest  & \nv{vsfull/rf/delta}     & \nv{vsfull/rf/better}     & \nv{sig/rf/p} \\
    \bottomrule
  \end{tabular*}
\end{table}

\setlength{\dblfloatsep}{12pt}
\begin{table*}[b]
  \caption{Pooled macro-F1 (\%) per dataset before (FP32) and after (int8) post-training quantization, mean over
    three seeds.
    FP32 as in \autoref{fig:results}. Bold: best FP32 and best int8 per dataset.
    SD over seeds: standard deviation of FP32 macro-F1 over seeds, mean over datasets.
    fails: the int8 model fails on at least one fold, because a divisor quantizes to zero.
    $\Delta$: mean change in points where the int8 model runs, the number of datasets in parentheses.}
  \label{tab:ptq}
  \footnotesize
  \setlength{\tabcolsep}{2pt}
  \begin{tabular*}{\textwidth}{@{\extracolsep{\fill}}lrrrrrrrrrrrrrrrr@{}}
\toprule
 & \multicolumn{2}{c}{\makebox[0pt]{MicroHAR}} & \multicolumn{2}{c}{\makebox[0pt]{LW-Light}} & \multicolumn{2}{c}{\makebox[0pt]{LITEWAY}} & \multicolumn{2}{c}{\makebox[0pt]{TinierHAR}} & \multicolumn{2}{c}{\makebox[0pt]{MLP-HAR}} & \multicolumn{2}{c}{\makebox[0pt]{TinyHAR}} & \multicolumn{2}{c}{\makebox[0pt]{CNN-HAR}} & \multicolumn{2}{c}{\makebox[0pt]{Rand.\ forest}} \\
\cmidrule(lr){2-3}\cmidrule(lr){4-5}\cmidrule(lr){6-7}\cmidrule(lr){8-9}\cmidrule(lr){10-11}\cmidrule(lr){12-13}\cmidrule(lr){14-15}\cmidrule(lr){16-17}
Dataset & FP32 & int8 & FP32 & int8 & FP32 & int8 & FP32 & int8 & FP32 & int8 & FP32 & int8 & FP32 & int8 & FP32 & int8 \\
\midrule
WISDM & 82.0 & 80.2 & 77.8 & 72.5 & 77.5 & 63.7 & 81.5 & 78.6 & 74.7 & 6.2 & \textbf{83.9} & fails & 81.9 & \textbf{81.5} & 71.9 & 71.7 \\
UniMiB-SHAR & 56.4 & 46.5 & 53.0 & 40.1 & 40.5 & 13.3 & 58.1 & 38.6 & 38.1 & 1.7 & 57.4 & fails & \textbf{63.0} & \textbf{58.4} & 44.9 & 44.1 \\
HAPT & 81.8 & 80.1 & 78.6 & 74.8 & 78.0 & 64.4 & \textbf{83.6} & 78.0 & 81.6 & 4.3 & 81.7 & fails & 82.9 & \textbf{83.0} & 67.8 & 67.4 \\
UTD-MHAD & 70.6 & 69.5 & 69.2 & 66.8 & 57.1 & 33.1 & 76.7 & fails & 72.1 & 1.0 & \textbf{78.7} & fails & 77.5 & \textbf{77.0} & 59.7 & 59.6 \\
USC-HAD & \textbf{77.1} & \textbf{74.4} & 75.6 & 66.8 & 70.3 & 41.6 & 76.3 & 69.0 & 75.1 & 3.2 & 76.1 & fails & 72.3 & 68.5 & 73.0 & 66.8 \\
HHAR & 83.6 & 81.9 & 82.2 & 79.1 & 81.5 & 62.5 & 83.3 & 80.4 & 77.9 & 10.6 & 84.0 & fails & \textbf{84.6} & \textbf{84.1} & 75.8 & 76.0 \\
w-HAR & 76.2 & \textbf{73.0} & 69.3 & 58.0 & 62.2 & 42.0 & \textbf{80.2} & 62.0 & 66.2 & 4.3 & 73.0 & fails & 72.8 & 64.5 & 67.4 & 68.4 \\
UCI-HAR & 95.0 & 94.2 & \textbf{95.9} & \textbf{95.3} & 89.8 & 77.9 & 94.7 & 93.3 & 92.7 & 7.7 & 94.6 & fails & 94.3 & 93.8 & 84.3 & 84.1 \\
WEAR & \textbf{87.9} & \textbf{87.7} & 85.4 & 84.5 & 85.7 & 71.8 & 85.4 & 83.2 & 84.0 & 0.9 & 85.2 & fails & 86.2 & 85.5 & 86.9 & 86.7 \\
MotionSense & \textbf{92.6} & \textbf{92.8} & 91.3 & 88.6 & 92.3 & 76.7 & 91.0 & 89.3 & 90.3 & 8.8 & 91.9 & fails & 91.2 & 90.1 & 91.8 & 91.7 \\
MHEALTH & 94.8 & 94.7 & 94.0 & 93.0 & 92.8 & 77.5 & 91.3 & 90.1 & 89.3 & 2.1 & 90.7 & 90.9 & 92.8 & 92.2 & \textbf{95.2} & \textbf{95.0} \\
UMAFall & 58.2 & 57.2 & 58.0 & 55.5 & 58.0 & 36.3 & 58.1 & 56.7 & 54.5 & 3.0 & 56.0 & 55.0 & 57.3 & 55.1 & \textbf{58.8} & \textbf{58.4} \\
UP-Fall & 60.5 & 61.4 & 60.4 & 59.8 & 64.0 & 60.0 & 57.3 & 57.1 & 56.1 & 3.0 & 58.6 & 58.8 & 56.3 & 56.1 & \textbf{69.9} & \textbf{70.2} \\
DSADS & 89.6 & 89.7 & \textbf{91.0} & \textbf{90.2} & 90.7 & 85.0 & 88.0 & 88.3 & 87.4 & 0.5 & 85.6 & 85.8 & 88.0 & 87.9 & 90.1 & 89.9 \\
PAMAP2 & 83.0 & 82.0 & 84.1 & 80.0 & 79.6 & 72.8 & 83.6 & 81.8 & 80.9 & 2.1 & 79.6 & 79.3 & 82.5 & 81.6 & \textbf{86.9} & \textbf{86.6} \\
SAD & \textbf{99.6} & \textbf{99.7} & 98.6 & 99.0 & 98.6 & 96.2 & 95.2 & 96.2 & 97.3 & 5.7 & 97.6 & 97.8 & 96.3 & 96.4 & 98.2 & 98.0 \\
\midrule
Mean FP32 & \multicolumn{2}{c}{80.6} & \multicolumn{2}{c}{79.0} & \multicolumn{2}{c}{76.1} & \multicolumn{2}{c}{80.3} & \multicolumn{2}{c}{76.1} & \multicolumn{2}{c}{79.7} & \multicolumn{2}{c}{80.0} & \multicolumn{2}{c}{76.4} \\
SD over seeds & \multicolumn{2}{c}{1.5} & \multicolumn{2}{c}{1.5} & \multicolumn{2}{c}{2.6} & \multicolumn{2}{c}{1.2} & \multicolumn{2}{c}{1.2} & \multicolumn{2}{c}{1.6} & \multicolumn{2}{c}{1.3} & \multicolumn{2}{c}{0.6} \\
$\Delta$ (datasets) & \multicolumn{2}{c}{$-1.5$ (16)} & \multicolumn{2}{c}{$-3.8$ (16)} & \multicolumn{2}{c}{$-15.2$ (16)} & \multicolumn{2}{c}{$-4.3$ (15)} & \multicolumn{2}{c}{$-72.1$ (16)} & \multicolumn{2}{c}{$-0.1$ (6)} & \multicolumn{2}{c}{$-1.5$ (16)} & \multicolumn{2}{c}{$-0.5$ (16)} \\
\bottomrule
\end{tabular*}

\end{table*}

\begin{table*}[b]
  \caption{Complete int8 deployments on the nRF5340, ordered by number of channels $C$.
    Lat.: mean latency per window in ms.
    RAM: peak RAM, the used tensor arena, in KB.
    Flash: size of the firmware, model and runtime, in KB.
    Random forest: plain C firmware instead of TFLM, RAM: its working buffers.
    Bold: lowest per dataset among the neural deployments that fit, and the random forest where it is lower still.
    $^\dagger$: slower than the real-time budget of 1.5\,s.
    --: the deployment does not fit into the RAM or the flash of the board.}
  \label{tab:deployment}
  \scriptsize
  \setlength{\tabcolsep}{1pt}
  \begin{tabular*}{\textwidth}{@{\extracolsep{\fill}}lrrrrrrrrrrrrrrrrrrrrrrrrr@{}}
  \toprule
  & & \multicolumn{3}{c}{MicroHAR} & \multicolumn{3}{c}{LITEWAY-Light} & \multicolumn{3}{c}{LITEWAY} & \multicolumn{3}{c}{TinierHAR} & \multicolumn{3}{c}{MLP-HAR} & \multicolumn{3}{c}{TinyHAR} & \multicolumn{3}{c}{CNN-HAR} & \multicolumn{3}{c}{Random forest} \\
  \cmidrule(lr){3-5}\cmidrule(lr){6-8}\cmidrule(lr){9-11}\cmidrule(lr){12-14}\cmidrule(lr){15-17}\cmidrule(lr){18-20}\cmidrule(lr){21-23}\cmidrule(lr){24-26}
  Dataset & $C$ & Lat. & RAM & Flash & Lat. & RAM & Flash & Lat. & RAM & Flash & Lat. & RAM & Flash & Lat. & RAM & Flash & Lat. & RAM & Flash & Lat. & RAM & Flash & Lat. & RAM & Flash \\
  \midrule
    WISDM & 3 & \textbf{7.0} & \textbf{4.5} & \textbf{131} & 23.5 & 10.2 & 174 & 51.2 & 11.7 & 177 & 91.0 & 68.7 & 284 & 48.0 & 22.2 & 191 & 190 & 40.0 & 296 & 488 & 48.4 & 204 & \textbf{0.4} & \textbf{0.9} & 169 \\
    UniMiB-SHAR & 3 & \textbf{16.4} & \textbf{5.9} & \textbf{133} & 57.4 & 15.0 & 176 & 123 & 14.5 & 179 & 224 & 160 & 436 & 148 & 32.3 & 367 & 614 & 125 & 530 & 1{,}556$^\dagger$ & 122 & 210 & \textbf{0.6} & \textbf{2.1} & 336 \\
    HAPT & 6 & \textbf{29.3} & \textbf{8.5} & \textbf{136} & 93.7 & 23.1 & 178 & 198 & 19.0 & 181 & 273 & 160 & 440 & 309 & 40.4 & 389 & 903 & 145 & 537 & 2{,}524$^\dagger$ & 203 & 233 & \textbf{0.8} & \textbf{3.9} & 192 \\
    UTD-MHAD & 6 & \textbf{29.4} & \textbf{8.6} & \textbf{137} & 93.9 & 23.2 & 179 & 198 & 19.1 & 182 & 273 & 160 & 440 & 309 & 40.5 & 391 & 904 & 145 & 538 & 2{,}525$^\dagger$ & 203 & 239 & \textbf{1.0} & \textbf{4.0} & \textbf{108} \\
    HHAR & 6 & \textbf{29.2} & \textbf{8.5} & \textbf{135} & 93.7 & 23.1 & 178 & 198 & 18.9 & 181 & 273 & 160 & 439 & 308 & 40.4 & 389 & 903 & 145 & 536 & 2{,}523$^\dagger$ & 203 & 230 & \textbf{0.9} & \textbf{3.9} & 226 \\
    USC-HAD & 6 & \textbf{50.0} & \textbf{13.2} & \textbf{140} & 185 & 38.8 & 182 & 397 & 27.7 & 185 & -- & -- & -- & 857 & 65.1 & 1{,}015 & 1{,}908$^\dagger$ & 303 & 913 & 5{,}312$^\dagger$ & 400 & 236 & \textbf{1.3} & \textbf{7.7} & 223 \\
    w-HAR & 7 & \textbf{142} & \textbf{30.1} & \textbf{154} & 523 & 99.7 & 196 & 1{,}106 & 61.5 & 199 & -- & -- & -- & -- & -- & -- & -- & -- & -- & -- & -- & -- & \textbf{3.3} & \textbf{22.1} & \textbf{108} \\
    UCI-HAR & 9 & \textbf{42.3} & \textbf{10.8} & \textbf{138} & 131 & 31.3 & 181 & 271 & 23.5 & 184 & 319 & 161 & 443 & 505 & 48.6 & 421 & 1{,}166 & 164 & 544 & 3{,}559$^\dagger$ & 298 & 255 & \textbf{1.1} & \textbf{5.7} & 148 \\
    WEAR & 12 & \textbf{55.5} & \textbf{13.3} & \textbf{142} & 167 & 39.5 & 185 & 348 & 28.2 & 188 & 374 & 166 & 448 & 683 & 56.9 & 465 & 1{,}482 & 184 & 553 & 4{,}464$^\dagger$ & 393 & 286 & \textbf{1.7} & \textbf{7.5} & 435 \\
    MotionSense & 18 & \textbf{81.5} & \textbf{18.0} & \textbf{146} & 240 & 55.8 & 190 & 494 & 37.3 & 193 & 470 & 177 & 455 & 1{,}175 & 73.2 & 578 & 2{,}007$^\dagger$ & 222 & 567 & -- & -- & -- & \textbf{2.2} & \textbf{11.0} & \textbf{126} \\
    MHEALTH & 23 & \textbf{103} & \textbf{22.0} & \textbf{151} & 301 & 69.6 & 195 & 619 & 45.0 & 198 & 554 & 185 & 462 & 1{,}621$^\dagger$ & 86.9 & 707 & 2{,}475$^\dagger$ & 255 & 581 & -- & -- & -- & \textbf{2.7} & \textbf{14.0} & \textbf{96.6} \\
    UMAFall & 39 & \textbf{598} & \textbf{121} & \textbf{235} & 1{,}966$^\dagger$ & 421 & 279 & 4{,}097$^\dagger$ & 241 & 282 & -- & -- & -- & -- & -- & -- & -- & -- & -- & -- & -- & -- & \textbf{15.3} & \textbf{93.0} & 277 \\
    UP-Fall & 42 & \textbf{77.3} & \textbf{18.6} & \textbf{153} & 212 & 53.8 & 199 & 442 & 37.0 & 201 & 354 & 87.5 & 322 & -- & -- & -- & 1{,}424 & 128 & 383 & -- & -- & -- & \textbf{2.2} & \textbf{10.4} & 200 \\
    DSADS & 45 & \textbf{103} & \textbf{23.0} & \textbf{157} & 286 & 69.7 & 203 & 571 & 51.7 & 206 & 454 & 113 & 349 & -- & -- & -- & 2{,}052$^\dagger$ & 181 & 434 & -- & -- & -- & \textbf{2.1} & \textbf{13.8} & 171 \\
    PAMAP2 & 52 & \textbf{399} & \textbf{83.5} & \textbf{208} & 1{,}297 & 284 & 254 & 2{,}701$^\dagger$ & 165 & 256 & -- & -- & -- & -- & -- & -- & -- & -- & -- & -- & -- & -- & \textbf{10.2} & \textbf{62.1} & 267 \\
    SAD & 60 & \textbf{265} & \textbf{51.4} & \textbf{183} & 752 & 171 & 230 & 1{,}537$^\dagger$ & 101 & 233 & 1{,}173 & 249 & 511 & -- & -- & -- & -- & -- & -- & -- & -- & -- & \textbf{6.7} & \textbf{36.1} & \textbf{115} \\
  \bottomrule
\end{tabular*}

\end{table*}

\begin{table*}[t]
  \caption{Activity groups of \autoref{sec:res-activity}: the classes of each dataset, by name as in the WHAR Datasets library.
    Not grouped: classes that fit no group, such as gestures and household tasks, left out of the comparison per group.}
  \label{tab:activity-groups}
  \scriptsize
  \setlength{\tabcolsep}{3pt}
  \begin{tabular*}{\textwidth}{@{\extracolsep{\fill}}lp{0.12\textwidth}p{0.27\textwidth}p{0.16\textwidth}p{0.12\textwidth}p{0.17\textwidth}@{}}
  \toprule
  Dataset & Static postures & Periodic activities & Postural transitions & Falls & Not grouped \\
  \midrule
  WISDM & \raggedright Sitting, Standing & \raggedright Walking, Jogging, Upstairs, Downstairs & \raggedright -- & \raggedright -- & \raggedright -- \tabularnewline\addlinespace[2pt]
  UniMiB-SHAR & \raggedright -- & \raggedright Walking, Running, Going Up S, Jumping, Going Down S & \raggedright Standing Up Fs, Standing Up Fl, Lying Down Fs, Sitting Down & \raggedright Falling Forw, Falling Right, Falling Back, Hitting Obstacle, Falling With Ps, Falling Back Sc, Syncope, Falling Left & \raggedright -- \tabularnewline\addlinespace[2pt]
  HAPT & \raggedright Sitting, Standing, Laying & \raggedright Walking, Walking Upstairs, Walking Downstairs & \raggedright Stand To Sit, Sit To Stand, Sit To Lie, Lie To Sit, Stand To Lie, Lie To Stand & \raggedright -- & \raggedright -- \tabularnewline\addlinespace[2pt]
  UTD-MHAD & \raggedright -- & \raggedright Jog, Walk & \raggedright Sit To Stand, Stand To Sit & \raggedright -- & \raggedright Swipe Left, Swipe Right, Wave, Clap, Throw, Arm Cross, Basketball Shoot, Draw X, Draw Circle Clockwise, Draw Circle Counterclockwise, Draw Triangle, Bowling, Boxing, Baseball Swing, Tennis Swing, Arm Curl, Tennis Serve, Two Hand Push, Knock, Catch, Pick Up And Throw, Lunge, Squat \tabularnewline\addlinespace[2pt]
  USC-HAD & \raggedright Sitting, Standing, Sleeping & \raggedright Walking Forward, Walking Left, Walking Right, Walking Upstairs, Walking Downstairs, Running Forward, Jumping Up & \raggedright -- & \raggedright -- & \raggedright Elevator Up, Elevator Down \tabularnewline\addlinespace[2pt]
  HHAR & \raggedright Sit, Stand & \raggedright Bike, Walk, Stairsup, Stairsdown & \raggedright -- & \raggedright -- & \raggedright -- \tabularnewline\addlinespace[2pt]
  w-HAR & \raggedright Sitting, Standing, Lying & \raggedright Walking, Jumping, Upstairs, Downstairs & \raggedright Transition & \raggedright -- & \raggedright Unknown \tabularnewline\addlinespace[2pt]
  UCI-HAR & \raggedright Sitting, Standing, Laying & \raggedright Walking, Walking Upstairs, Walking Downstairs & \raggedright -- & \raggedright -- & \raggedright -- \tabularnewline\addlinespace[2pt]
  WEAR & \raggedright -- & \raggedright Bench Dips, Burpees, Jogging, Jogging Butt Kicks, Jogging Rotating Arms, Jogging Sidesteps, Jogging Skipping, Lunges, Lunges Complex, Push Ups, Push Ups Complex, Sit Ups, Sit Ups Complex & \raggedright -- & \raggedright -- & \raggedright Stretching Hamstrings, Stretching Lumbar Rotation, Stretching Lunging, Stretching Shoulders, Stretching Triceps \tabularnewline\addlinespace[2pt]
  MotionSense & \raggedright Sitting, Standing & \raggedright Downstairs, Upstairs, Walking, Jogging & \raggedright -- & \raggedright -- & \raggedright -- \tabularnewline\addlinespace[2pt]
  MHEALTH & \raggedright Standing Still, Sitting And Relaxing, Lying Down & \raggedright Walking, Climbing Stairs, Waist Bends Forward, Frontal Elevation Of Arms, Knees Bending Crouching, Cycling, Jogging, Running, Jump Front And Back & \raggedright -- & \raggedright -- & \raggedright Unknown \tabularnewline\addlinespace[2pt]
  UMAFall & \raggedright -- & \raggedright Walking, Jogging, Go Upstairs, Go Downstairs, Hopping & \raggedright Lying Down On Abed, Sitting Getting Up On Achair & \raggedright Forward Fall, Backward Fall, Lateral Fall & \raggedright Bending, Hands Up, Making Acall, Opening Door, Aplausing \tabularnewline\addlinespace[2pt]
  UP-Fall & \raggedright Standing, Sitting, Laying & \raggedright Walking, Jumping & \raggedright Picking Up An Object & \raggedright Falling Forward Using Hands, Falling Forward Using Knees, Falling Backwards, Falling Sideward, Falling Sitting In Empty Chair & \raggedright -- \tabularnewline\addlinespace[2pt]
  DSADS & \raggedright Sitting, Standing, Lying On Back, Lying On Right Side, Standing In An Elevator Still & \raggedright Ascending Stairs, Descending Stairs, Walking In A Parking Lot, Walking On Treadmill Flat 4 Km H, Walking On Treadmill 15° Incline 4 Km H, Running On Treadmill 8 Km H, Exercising On A Stepper, Exercising On A Cross Trainer, Cycling On Exercise Bike Horizontal, Cycling On Exercise Bike Vertical, Rowing, Jumping & \raggedright -- & \raggedright -- & \raggedright Moving Around In An Elevator, Playing Basketball \tabularnewline\addlinespace[2pt]
  PAMAP2 & \raggedright Lying, Sitting, Standing & \raggedright Ascending Stairs, Descending Stairs, Walking, Cycling, Nordic Walking, Running, Rope Jumping & \raggedright -- & \raggedright -- & \raggedright Other, Ironing, Vacuum Cleaning \tabularnewline\addlinespace[2pt]
  SAD & \raggedright Standing, Sitting & \raggedright Walking, Jogging, Biking, Upstairs, Downstairs & \raggedright -- & \raggedright -- & \raggedright -- \tabularnewline\addlinespace[2pt]
  \midrule
  Classes & 34 & 89 & 16 & 16 & 42 \\
  \bottomrule
\end{tabular*}

\end{table*}

\clearpage

\end{document}